\documentclass[letterpaper, 10 pt, conference]{template/ieeeconf}  

\IEEEoverridecommandlockouts                              

\usepackage{newtxtext}
\usepackage{amsmath} 
\usepackage{amssymb}  
\usepackage{newtxmath}
\usepackage{graphicx}
\usepackage{subcaption}
\usepackage[compatibility=false]{caption}
\long\def\invis#1{}
\usepackage{cite}
\usepackage{url}
\usepackage{hyphenat}
\usepackage{systeme}

\usepackage{bm}
\usepackage{xcolor}
\usepackage[linesnumbered,ruled]{algorithm2e}
\usepackage{siunitx}
\usepackage{enumerate}
\usepackage{mathtools}
\usepackage{booktabs}

\usepackage[utf8]{inputenc}
\usepackage{pgfplots}
\usepackage{tikz}
\usepackage{gensymb}
\usepackage{pgfplotstable}
\usepgfplotslibrary{colormaps}
\pgfplotsset{colormap/hot}
\pgfplotsset{width=9cm,compat=1.9}
\pgfplotsset{layers/my layer set/.define layer set={background,main,foreground}{ },set layers=my layer set,}
\usepackage{tabularx}
\usepackage{multirow}
\usepackage{placeins}
\definecolor{darkblue}{rgb}{0.0, 0.0, 0.55}
\definecolor{lightblue}{HTML}{DAE3F3}

\newcommand\etal{\textit{et al.\ }}

\newcommand\bmat{\begin{bmatrix}}
\newcommand\emat{\end{bmatrix}}
\usepackage{textcomp}
\usepackage{svg}
\usepackage{algpseudocode}
\usepackage{makecell}
\usepackage{soul}

\usepackage{pifont}

\def\BibTeX{{\rm B\kern-.05em{\sc i\kern-.025em b}\kern-.08em
    T\kern-.1667em\lower.7ex\hbox{E}\kern-.125emX}}

\def\floatsep{4.0pt}
\def\textfloatsep{0.0pt}
\def\dblfloatsep{4.0pt}
\def\dbltextfloatsep{4.0pt}

\DeclarePairedDelimiterX{\norm}[1]{\lVert}{\rVert}{#1}

\DeclareMathSymbol{\shortminus}{\mathbin}{AMSa}{"39}

\usepackage{fp}
\FPset{\pb}{0}
\newcommand{\pagebudget}[1]{}

\usepackage{todonotes}

\newif\ifmarkchange

\definecolor{changed}{rgb}{0.0,0.0,0.0}
\ifmarkchange
\definecolor{changed}{rgb}{0.91, 0.05, 0.05}
\fi

\makeatletter
\let\NAT@parse\undefined
\makeatother

\usepackage[colorlinks=true, citecolor=darkblue, linkcolor=darkblue, urlcolor=darkblue]{hyperref}

\title{\LARGE \bf
OmniSVIn: Omnidirectional Underwater Visual-Inertial SLAM
}

\author{Jinyuan Guo$^{1}$, Ioannis Rekleitis$^{1}$
    \thanks{$^{1}$Autonomous Field Robotics Lab, Department of Mechanical Engineering,
            University of Delaware, Newark, DE 19716, USA
            {\tt\small \{alexguo, yiannisr\}@udel.edu}}%
}

\begin{document}

\maketitle
\thispagestyle{empty}
\pagestyle{empty}

\begin{abstract}
Underwater visual--inertial SLAM (VI-SLAM) 
is challenged by low visibility, turbidity, color distortion, dynamic illumination, 
and insufficient texture.
We present OmniSVIn, to our knowledge the first fully omnidirectional underwater VI-SLAM system. 
It processes raw images from a dual-opposing-fisheye action camera using the double-sphere model, 
preserving 360 degree coverage without remapping or field-of-view loss. 
Deferred landmark promotion and finite-landmark retention 
improve landmark persistence and robustness in spite of uncertain underwater observations. 
Opposing-fisheye tracking and keyframe selection policy, 
together with cross-camera loop closure, exploit complementary views for steady tracking
and full surround revisits to improve global map consistency.
We also introduce OmniAqua, the first underwater omnidirectional VI-SLAM dataset, 
of hours-long challenging cave and shipwreck visual--inertial sequences.
On OmniAqua, OmniSVIn maintained uninterrupted tracking 
and produced globally consistent trajectory estimates and landmark maps. 
These results demonstrate that robust underwater SLAM is achievable with one compact, lightweight, affordable, omnidirectional action camera.
Code and datasets are publicly available at \url{https://omnisvin.github.io/}.
\end{abstract}

\section{INTRODUCTION}

Underwater localization and mapping supports infrastructure inspection, marine archaeology,
environmental monitoring, and the exploration of caves and other confined environments~\cite{wang2023overview,RahmanICRA2018,WangICRA2023}.
Because satellite navigation is unavailable underwater, dead-reckoning errors accumulate throughout a mission;
simultaneous localization and mapping (SLAM) limits this drift by jointly estimating platform motion and environmental structure.
Visual--inertial SLAM (VI-SLAM) is attractive because compact cameras provide information-rich measurements.
However, attenuation, backscatter, color distortion, varying illumination, and insufficient texture
produce intermittent and unevenly distributed visual constraints~\cite{JoshiIROS2019,islam2024computer}.
With a narrow field of view (FoV), modest rotations, occlusions, or local visibility changes
can remove most usable scene content and cause rapid drift or tracking failure.

Underwater SLAM systems widely employ acoustic, visual, or multimodal sensing.
Acoustic measurements remain informative under poor visibility and are often fused with cameras,
an inertial measurement unit (IMU), and a depth sensor.
For example, SVIn2 tightly couples sonar, stereo vision, inertial, and depth measurements with loop closure~\cite{RahmanICRA2018,RahmanIROS2019a},
whereas Vargas \etal incorporate acoustic odometry as a motion prior for visual SLAM~\cite{vargas2021robust}.
Related systems extend visual--inertial estimates to real-time dense reconstruction~\cite{WangICRA2023},
or combine Doppler Velocity Log (DVL)--inertial--depth localization with stereo mapping in low-texture scenes~\cite{song2024turtlmap}.
These approaches broaden the operating envelope but typically require custom sensor suites,
increasing cost, calibration effort, and deployment complexity.
At the opposite extreme, a single inexpensive action camera can support underwater visual--inertial mapping~\cite{JoshiICRA2022},
but its directional view may miss reliable texture elsewhere around the platform.

Large-FoV cameras increase inter-frame overlap and improve motion observability~\cite{zhang2016benefit,rituerto2010comparison,caruso2015large}.
Fisheye and omnidirectional systems have consequently explored native fisheye projection, wide-baseline rigs,
and multi-fisheye sensing~\cite{liu2017direct,seok2019rovo,won2020omnislam,zhang2023bamf,gallagher2023system}.
However, perspective remapping sacrifices peripheral information, while full-surround systems generally require larger multicamera rigs
and are not designed for practical underwater deployment. 
Moreover, at equal image resolution, fisheye cameras trade longer feature tracks for lower angular sampling density and greater depth uncertainty~\cite{zhang2016benefit}.
Wide-angle projection models must also represent extreme peripheral rays without singularities or iterative inversion~\cite{huai2024geometric}.
A compact underwater system is therefore required to preserve the native FoV while handling sustained underwater visual degradation,
and complementary, largely non-overlapping views.

\begin{figure}[!t]
    \centering
    \includegraphics[width=0.9\linewidth]{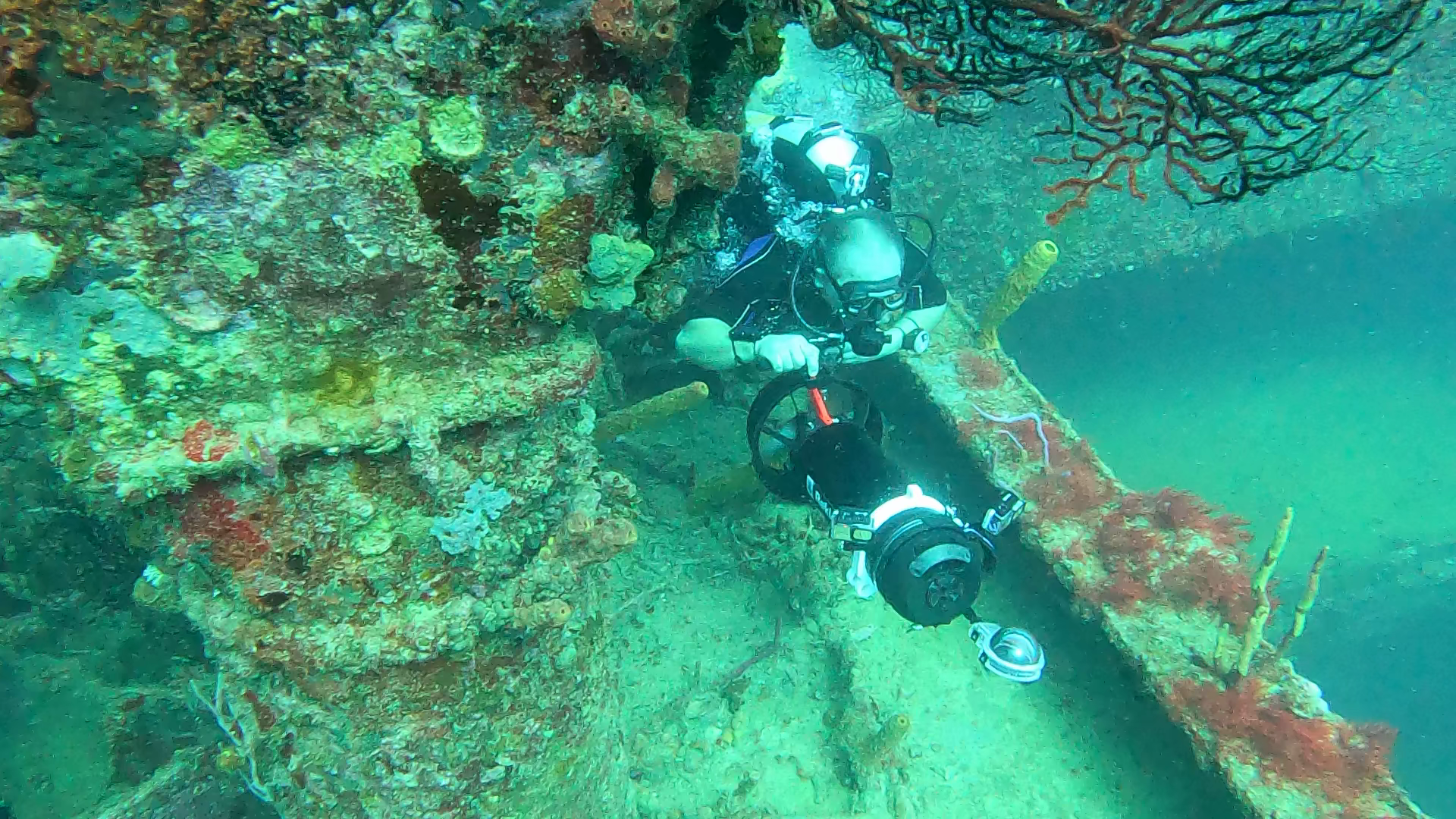}
    \caption{The Insta360 X5 mounted on the front of a diver propulsion vehicle (DPV) during a deployment over the SS Stavronikita shipwreck, Barbados. }
    \label{fig:deployment_pic_stav}
\end{figure}

To this end, we propose OmniSVIn, the first fully omnidirectional underwater VI-SLAM system, 
by augmenting the state-of-the-art underwater multi-sensor SLAM system SVIn2~\cite{RahmanIROS2019a}.
It processes raw dual fisheye streams using the double-sphere (DS) model~\cite{usenko2018double},
preserving full $360^\circ$ coverage without perspective remapping.
Deferred multiview landmark promotion and finite-landmark retention balance rigorous initialization against landmark depletion,
while opposing-fisheye tracking and keyframe selection, together with cross-camera loop closure detection, exploit whichever view remains informative.

To our knowledge, there are no public underwater benchmarks of prolonged, omnidirectional, visual--inertial operations.
We therefore introduce OmniAqua, the first underwater omnidirectional VI-SLAM dataset, containing hours-long cave and shipwreck sequences with varying illumination, amounts of texture, and also dynamic scene elements.
Across these sequences, OmniSVIn maintains uninterrupted tracking and produces globally consistent trajectory estimates
and landmark maps using the data from a single compact action camera (Figure~\ref{fig:deployment_pic_stav}). Experimental results in over 5.4 km of underwater trajectories demonstrate the robustness of the proposed framework.  

The contributions of this work are twofold: two methodological advances (i,ii)
and two engineering resources (iii,iv).
\begin{enumerate}[(i)]
    \item \emph{Omnidirectional underwater VI-SLAM:} OmniSVIn processes raw dual-opposing-fisheye imagery
    with the native DS camera model, preserving the complete $360^\circ$ FoV.
    Deferred landmark promotion and finite-landmark retention improve landmark reliability and persistence under uncertain underwater observations.
    \item \emph{Full-surround tracking and loop closure:} Opposing-fisheye tracking and keyframe selection allow either healthy view to sustain state estimation.
    Cross-camera loop closure exploits full-surround revisits to improve global map consistency.
    \item \emph{ROS2 telemetry extraction:} We release a package that extracts and synchronizes dual-fisheye imagery and IMU measurements from Insta360 recordings into ROS~2 bags.
    \item \emph{OmniAqua SLAM dataset:} We release hours-long omnidirectional visual--inertial sequences spanning challenging cave and shipwreck environments with lighting variation, insufficient texture, and dynamic scene content.
\end{enumerate}

\section{RELATED WORK}
Large fields of view (FoVs) improve vision-based motion estimation when features surround the camera~\cite{zhang2016benefit,rituerto2010comparison},
as commonly occurs at coral reefs, archaeological sites, shipwrecks, and underwater caves.
We review camera models for omnidirectional vision, followed by omnidirectional and underwater visual--inertial SLAM systems.

\subsection{Camera Models for Omnidirectional Vision}
Fisheye projection models must balance angular coverage, calibration accuracy, and projection cost.
The pinhole model has closed-form projection and unprojection, but its domain is below $180^\circ$ and its accuracy typically degrades beyond a $120^\circ$ FoV, even with radial--tangential distortion~\cite{usenko2018double,huai2024geometric}.
Sphere-based models instead describe incoming rays directly.
The five-parameter unified camera model (UCM) represents central catadioptric and fisheye cameras and has a closed-form inverse~\cite{courbon2007generic,mei2007single}.
However, accurate fisheye calibration often requires additional radial and tangential distortion terms~\cite{ying2004can,usenko2018double}.
The six-parameter extended UCM (EUCM) replaces the sphere with an ellipsoid, increasing radial flexibility while retaining closed-form unprojection~\cite{khomutenko2015enhanced}.
Both models can admit rays beyond the forward hemisphere for suitable parameters, although their fit depends on the lens.

Models developed specifically for fisheye lenses provide different accuracy--efficiency trade-offs.
The eight-parameter Kannala--Brandt model (KB-8) maps incidence angle through a high-order polynomial and natively supports FoVs of at least $180^\circ$, but unprojection requires iterative root finding~\cite{kannala2006generic,huai2024geometric}.
When KB is implemented as distortion after pinhole projection, as in conventional Kalibr and OpenCV formulations, the $z=0$ singularity prevents such coverage~\cite{furgale2013unified,usenko2018double}.
The field-of-view (FOV) model natively spans at least $180^\circ$ with one distortion parameter and a closed-form inverse~\cite{devernay2001straight,usenko2018double},
while its trigonometric operations yield costs comparable to KB-8~\cite{usenko2018double,huai2024geometric}.
The six-parameter double-sphere (DS) model supports FoVs above $180^\circ$, provides closed-form projection and unprojection, and avoids trigonometric operations while approaching KB-8 accuracy~\cite{usenko2018double}.
These properties motivate our choice of the DS model, which preserves peripheral measurements that pinhole-based implementations or perspective remapping would discard.

\begin{figure*}[!t]
    \centering
    {\includegraphics[width=\linewidth]{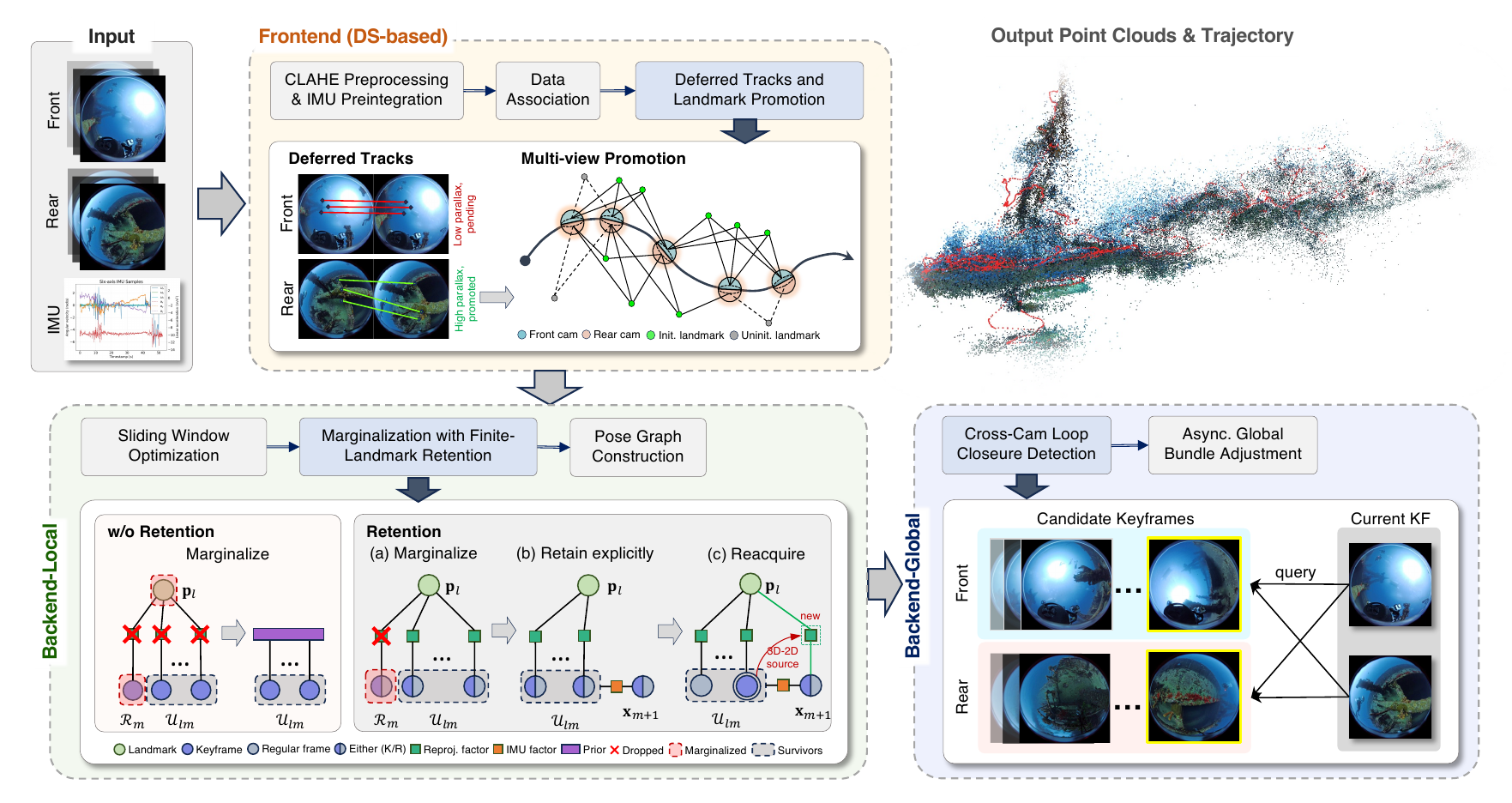}}
    \caption{\textbf{System Overview of OmniSVIn.} Our system augments SVIn2~\cite{RahmanIROS2019a}, a classical 
            optimization-based multimodal-sensor underwater SLAM framework, 
            comprising a frontend and a backend. 
            The components with \colorbox{lightblue}{blue background} indicate our key contributions.
            In OmniSVIn, whole FoV is preserved for all components thanks to the Double Sphere (DS) camera model.
            On the frontend side, only observations with sufficient parallax will trigger a multi-view triangulation
            to promote only well-constrained landmarks into the backend, 
            while low parallax observations will be deferred until enough parallax is accumulated. 
            In the backend, the proposed landmark retention policy keeps the landmarks 
            with surviving observations explicit in the factor graph,
            and provides sources for future observations to reacquire association 
            without extending the local window size impractically.
            Without the retention, when a keyframe is marginalized,
            the landmarks associated with it without new observations in the temporal window 
            will also be marginalized and become unmatchable.
            Finally, cross-camera loop closure detection and DS-based geometric verification is performed asynchronously to 
            achieve full-surrounding-aware revisit recognition and global map consistency.
            }
    \label{fig:system_overview} 
\end{figure*}

\subsection{Omnidirectional and Underwater Visual--Inertial SLAM}
General-purpose visual--inertial odometry (VIO) and VI-SLAM systems, 
such as OKVIS, OKVIS2, OKVIS2-X, ROVIO and VINS-Fusion~\cite{leutenegger2015keyframe,leutenegger2022okvis2,boche2025okvis2,bloesch2015robust,qin2025general},
are equipped with camera abstractions for fisheye calibration,
but their common pinhole-plus-distortion formulations cannot retain rays at or beyond $90^\circ$ from the optical axis.
ORB-SLAM3 instead applies a native KB model without stereo rectification, 
whereas BASALT supports native KB, EUCM, and DS projections~\cite{campos2021orb,usenko2019visual}.
Nevertheless, these systems do not explicitly exploit opposing views during keyframe or loop selection, 
nor do they model underwater visual degradation.
Underwater evaluations consequently report unreliable initialization or tracking 
when attenuation, blur, and suspended particles corrupt feature observations~\cite{JoshiIROS2019}.

Omnidirectional systems redesign more of the pipeline around angular coverage.
Direct methods extend photometric alignment to omnidirectional images, 
while raw fisheye-stereo odometry uses plane sweeping and temporal depth refinement without perspective rectification~\cite{caruso2015large,liu2017direct}.
ROVO and OmniSLAM coordinate wide-baseline cameras to 
maintain texture, view overlap, and dense depth across a surrounding rig~\cite{seok2019rovo,won2020omnislam}.
BAMF-SLAM jointly optimizes raw multi-fisheye correlations, 
dense depth, and inertial factors, and uses the enlarged FoV for wide-baseline loop closure~\cite{zhang2023bamf}.
Other systems combine native fisheye geometry with learned depth 
or learn distortion-aware spherical features for omnidirectional odometry~\cite{gallagher2023system,guo2026_360dvo}.
These methods exploit large FoVs through native projection, cross-view redundancy, or broader place recognition, 
but none explicitly addresses underwater image formation and transient marine features.

Underwater SLAM instead improves robustness through domain-aware processing and complementary sensing.
Early systems combined stereo or monocular tracking with acoustic ranging, 
DVL, pressure depth, inertial sensing, or global bundle adjustment~\cite{corke2007experiments,salvi2008visual,ShkurtiIROS2011,beall2011bundle}.
SVIn introduced profiling-sonar factors into OKVIS, 
and SVIn2 added contrast enhancement, pressure-depth fusion, depth-aided initialization, 
loop closure, and relocalization~\cite{RahmanICRA2018,RahmanIROS2019a}.
Later systems constrain visual failure using acoustic odometry, 
imaging sonar, or tightly coupled Doppler velocity and inertial factors~\cite{vargas2021robust,zhang2024integration,xu2025aqua,pan2025russo}.
Dense approaches further introduce underwater enhancement, 
low-texture recovery, medium-aware reconstruction, or event sensing~\cite{JoshiICRA2022,WangICRA2023,song2024turtlmap,liu2025underwater,liu2026aevins}.
However, these systems use limited perspective views or additional acoustic sensors, 
whereas omnidirectional methods lack underwater-specific robustness.
This separation motivates a compact VI-SLAM system that combines native full-FoV projection 
with underwater-aware landmark management and cross-camera place recognition.

\section{PROPOSED APPROACH}
Our approach, extended from SVIn2~\cite{RahmanIROS2019a}, is a tightly-coupled omnidirectional visual--inertial SLAM system 
that also accepts custom underwater sensor suites.
In this section, we only illustrate our omnidirectional visual--inertial SLAM contributions.
We first describe synchronized Insta360 telemetry extraction (Sec.~\ref{subsec:telemetry_extraction}),
then introduce the proposed system, OmniSVIn, discussing:
native double-sphere modeling (Sec.~\ref{subsec:ds_model}), 
deferred landmark initialization and retention (Sec.~\ref{subsec:landmark_init_retention}),
opposing-fisheye tracking and keyframe selection, and cross-camera loop closure detection (Sec.~\ref{subsec:omni_slam}).
The system overview is illustrated in Fig. \ref{fig:system_overview}.

\subsection{Insta360 Telemetry Extraction and Visual--Inertial Synchronization}
\label{subsec:telemetry_extraction}
\begin{figure}[!t]
    \centering
    {\includegraphics[width=0.95\linewidth]{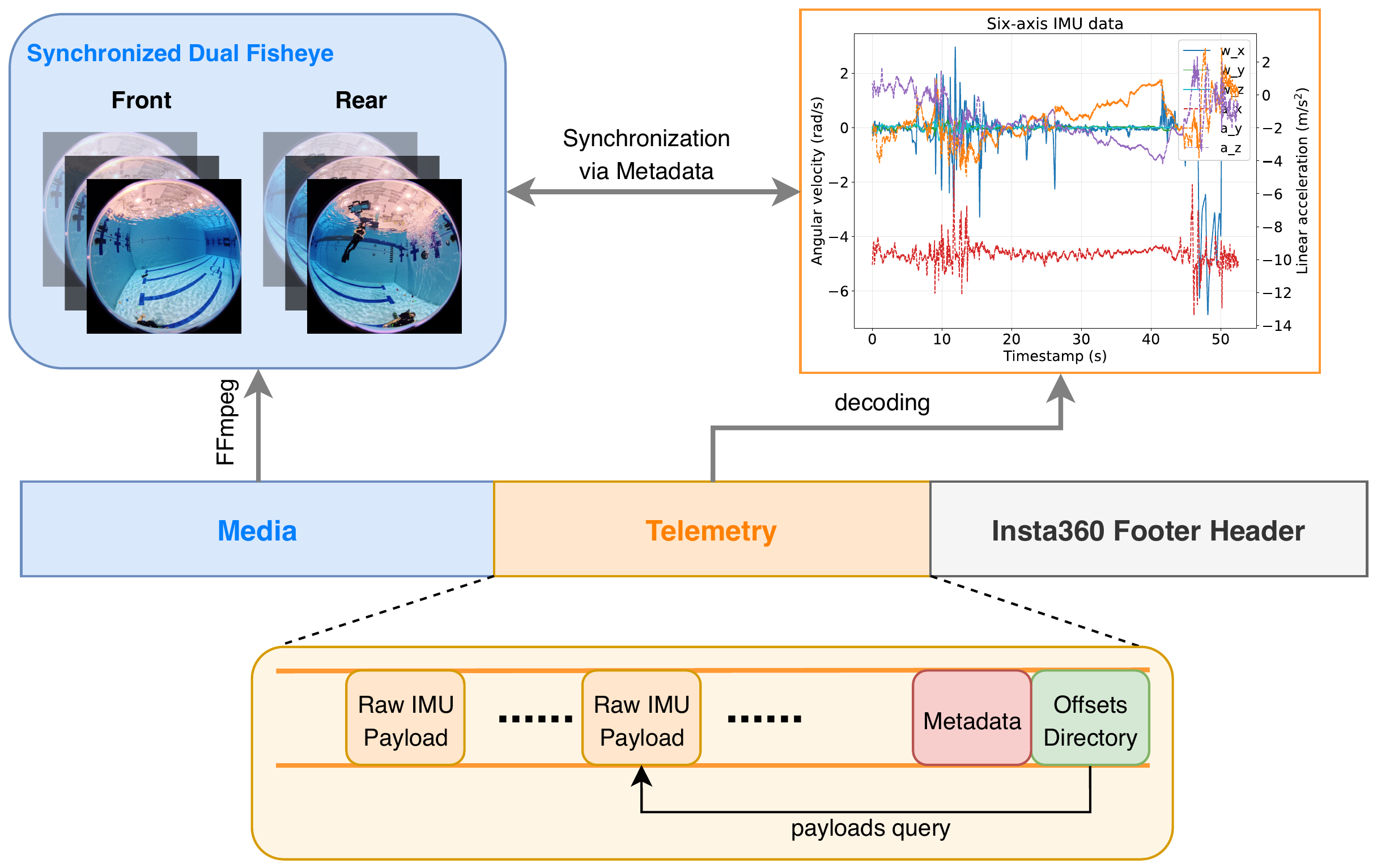}}
    \caption{The telemetry extraction and synchronization pipeline for the Insta360 videos.}
    \label{fig:telemetry_parsing} 
\end{figure}

Action-camera video containers encode inertial measurements in proprietary telemetry tracks.
In Insta360 recordings, a dedicated telemetry atom stores timestamped raw accelerometer and gyroscope samples.
To construct synchronized inputs for VI-SLAM, we extract these payloads using the atom's offset table 
and align the resulting IMU stream with both video streams.
The alignment is anchored by the initial frame timestamps recorded in the container metadata, 
establishing a common temporal reference for visual and inertial measurements.
Inspired by TelemetryParser~\cite{eddy2024telemetryparsersoftware}, 
our toolkit implements this workflow and exports the synchronized sensor streams 
as ROS bag files for integration with downstream robotic systems.
The complete pipeline is illustrated in Fig. \ref{fig:telemetry_parsing}.

\subsection{Double-Sphere Fisheye Camera Model}
\label{subsec:ds_model}
The synchronized visual streams next need to be mapped to
bearing rays without sacrificing the lenses' native wide-angle coverage.
Rectilinear remapping severely stretches peripheral pixels and cannot represent rays at or beyond
$90^\circ$ from the optical axis, thus discarding content from fisheye fields of view (FoVs) above
$180^\circ$. Equirectangular stitching is also unsuitable because parallax
between the two lens centers violates the single-viewpoint assumption near the seam. We therefore
apply the double-sphere (DS) model~\cite{usenko2018double} directly to each raw fisheye view,
preserving its full FoV while retaining closed-form projection, unprojection, and Jacobians.

Let $\mathbf{p}=[x,y,z]^T\in\Omega$ be a point in the camera frame,
$\mathbf{u}=[u,v]^T\in\Theta$ its pixel projection, and
$\mathbf{i}=[f_x,f_y,c_x,c_y,\xi,\alpha]^T$ the DS intrinsics. Define
\begin{align}
    d_1 &= \lVert\mathbf{p}\rVert_2, &
    z_\xi &= \xi d_1+z,\\
    d_2 &= \sqrt{x^2+y^2+z_\xi^2}, &
    N &= \alpha d_2+(1-\alpha)z_\xi .
\end{align}
The projection $\pi:\Omega\rightarrow\Theta$ is
\begin{equation}
    \pi(\mathbf{p},\mathbf{i})=
    \begin{bmatrix}f_x\,x/N+c_x & f_y\,y/N+c_y\end{bmatrix}^{T}.
\end{equation}
Here, $(f_x,f_y)$ and $(c_x,c_y)$ are the focal lengths and principal point,
whereas $\xi$ and $\alpha$ control the two-sphere geometry and blending, respectively.
Its valid 3D domain is
\begin{align}
    \Omega&=\{\mathbf{p}\in\mathbb{R}^3\mid z>-w_2d_1\}, &
    w_2&=\frac{w_1+\xi}{\sqrt{2w_1\xi+\xi^2+1}}, \\
    w_1&=
    \begin{cases}
        \alpha/(1-\alpha), & \alpha\leq 0.5,\\
        (1-\alpha)/\alpha, & \alpha>0.5.
    \end{cases}
\end{align}
Since this domain can include $z\leq0$, the DS model represents rays beyond
$90^\circ$ from the optical axis and therefore supports FoVs exceeding $180^\circ$.

For unprojection, let
\begin{align}
    m_x&=(u-c_x)/f_x, & m_y&=(v-c_y)/f_y,\\
    r^2&=m_x^2+m_y^2,\\
    m_z&=\frac{1-\alpha^2r^2}
    {\alpha\sqrt{1-(2\alpha-1)r^2}+1-\alpha},\\
    \lambda&=\frac{m_z\xi+\sqrt{m_z^2+(1-\xi^2)r^2}}{m_z^2+r^2}.
\end{align}
The corresponding bearing vector is obtained in closed form as
\begin{equation}
    \pi^{-1}(\mathbf{u},\mathbf{i})=
    \lambda\begin{bmatrix}m_x&m_y&m_z\end{bmatrix}^{T}
    -\begin{bmatrix}0&0&\xi\end{bmatrix}^{T}.
\end{equation}

Jacobians are required for bundle adjustment.
We follow the implementation by Usenko \etal~\cite{usenko2019visual}.
Define $\mathbf{q}=\nabla_{\mathbf{p}}N$ as
\begin{align}
\mathbf{q}=
\frac{\alpha}{d_2}
\begin{bmatrix}
x(1+\xi z_\xi/d_1)\\ y(1+\xi z_\xi/d_1)\\ z_\xi(1+\xi z/d_1)
\end{bmatrix}
+(1-\alpha)
\begin{bmatrix}\xi x/d_1\\ \xi y/d_1\\ 1+\xi z/d_1\end{bmatrix}.
\end{align}
The point and pose Jacobians then follow compactly as
\begin{align}
    \mathbf{J}_{\mathbf{p}}
    &=\frac{\partial\pi}{\partial\mathbf{p}}
    =\begin{bmatrix}f_x/N&0&0\\0&f_y/N&0\end{bmatrix}
    -\frac{1}{N^2}\begin{bmatrix}f_x\,x\\f_y\,y\end{bmatrix}\mathbf{q}^{T},\\
    \mathbf{J}_{\delta\bm{\xi}}
    &=\mathbf{J}_{\mathbf{p}}
    \begin{bmatrix}\mathbf{I}&-\mathbf{p}^{\wedge}\end{bmatrix}.
\end{align}
Here, $\delta\bm{\xi}$ is a left pose perturbation satisfying
$\mathbf{T}'=\exp(\delta\bm{\xi}^{\wedge})\mathbf{T}$, and
$\mathbf{p}^{\wedge}$ denotes the skew-symmetric matrix of $\mathbf{p}$.

\subsection{Landmark Initialization and Retention for Underwater SLAM}
\label{subsec:landmark_init_retention}
\subsubsection{Deferred Bearing Tracks and Multi-view Landmark Promotion}
Underwater attenuation, backscatter, blur, and moving particles can produce short-lived correspondences.
Besides, compared with a perspective camera of equal resolution, 
a fisheye camera's reduced angular sampling density also increases bearing and depth uncertainty,
particularly at low parallax, despite its longer feature tracks, as reported in~\cite{zhang2016benefit}.
Rejecting every weak-depth match discards useful temporal identity,
whereas immediately triangulating it can inject an ill-conditioned landmark into the estimator.

We therefore separate correspondence acceptance from finite-depth initialization.
For two observations, calibrated DS back-projection and camera poses
yield unit world-frame bearings $\mathbf{r}_1$ and $\mathbf{r}_2$, whose parallax is given in eq. \eqref{eq:pending_track_parallax} ~\cite{irani1996parallax,sawhney19943d}
\begin{equation}
    \theta=\operatorname{atan2}\!\left(\|\mathbf{r}_1\!\times\!\mathbf{r}_2\|,
    \mathbf{r}_1^T\mathbf{r}_2\right).
    \label{eq:pending_track_parallax}
\end{equation}
A geometrically consistent match with insufficient parallax or baseline-to-range ratio is instead
classified as a pending track.
Its associations remain in the active frames, 
but no landmark state or reprojection residual is added to the optimization at this stage.
These calibrated bearings may still support relative-geometry outlier rejection 
while later observations accumulate.

Meanwhile, a finite two-view result only triggers multiview promotion; 
it is not used directly as the landmark estimate. 
For the active observations $\mathcal{O}_\ell$ of track $\ell$, 
with optical centers $\mathbf{o}_{fc}$ and unit bearings $\mathbf{r}_{fc}$, 
promotion then estimates the optimal landmark 
$\widehat{\mathbf{p}}_\ell$ as the least-squares perpendicular distances to all the rays, 
\begin{equation}
    \widehat{\mathbf{p}}_\ell=\operatorname*{arg\,min}_{\mathbf{p}}
    \sum_{(f,c)\in\mathcal{O}_\ell}
    \left\|(\mathbf{I}-\mathbf{r}_{fc}\mathbf{r}_{fc}^{T})
    (\mathbf{p}-\mathbf{o}_{fc})\right\|_2^2.
    \label{eq:multiview_landmark_promotion}
\end{equation}
A track is promoted to a finite landmark only after 
passing multiview geometric-consistency and DS-reprojection checks; 
otherwise, it remains pending for future observations.

\subsubsection{Finite-Landmark Retention}

Deferred pending-track promotion prevents uncertain bearing-only tracks
from entering the fixed-lag optimization,
but it can also delay landmark replenishment empirically.
Under weak visual conditions,
finite landmarks may therefore be marginalized faster than pending tracks acquire reliable depth,
depleting explicit 3D--2D constraints despite abundant temporal tracks.

\begin{figure}[tbp]
    \centering
    \begin{subfigure}{0.45\linewidth}
        \includegraphics[width=1\linewidth]{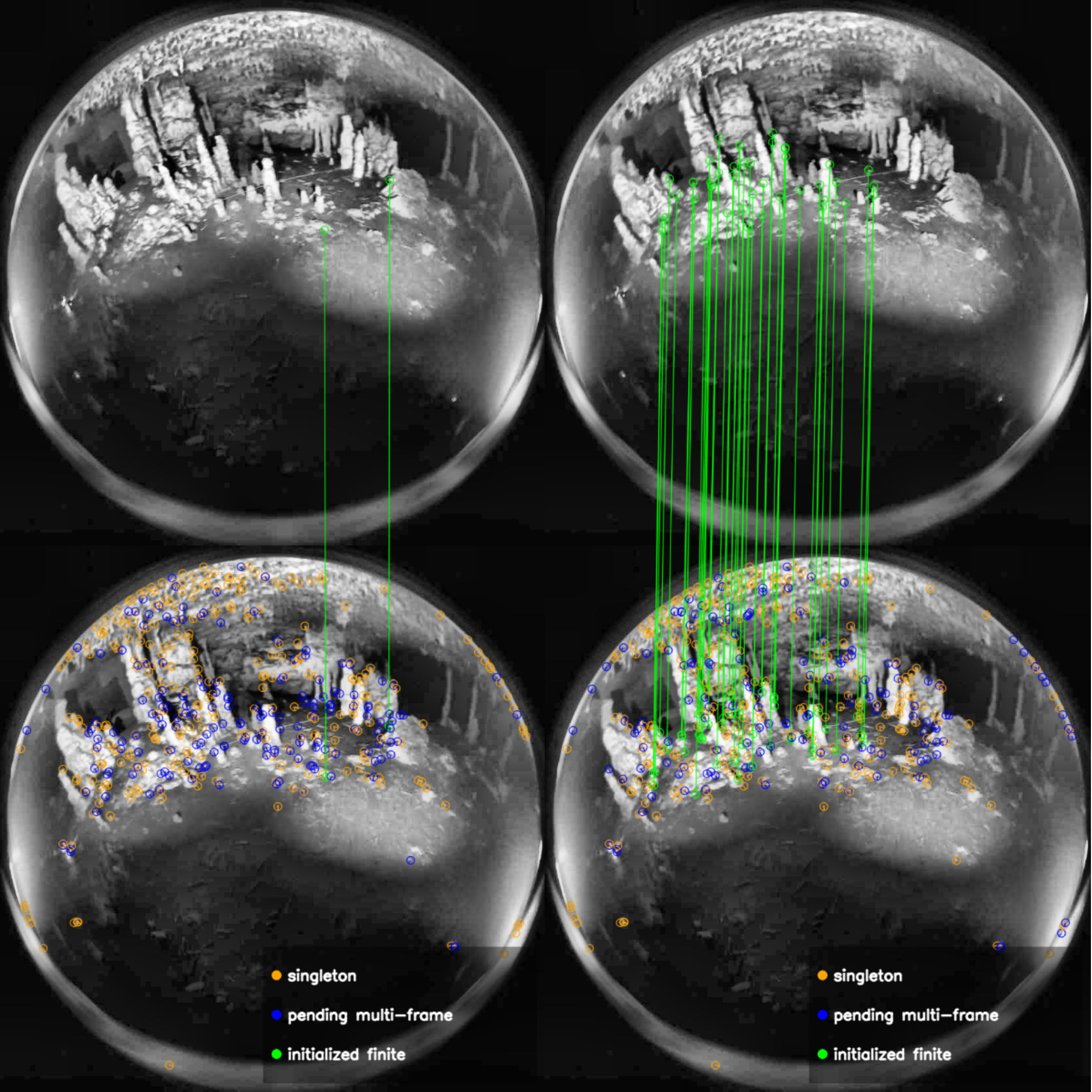}
        \caption{}
    \end{subfigure}
    \begin{subfigure}{0.45\linewidth}
        \includegraphics[width=1\linewidth]{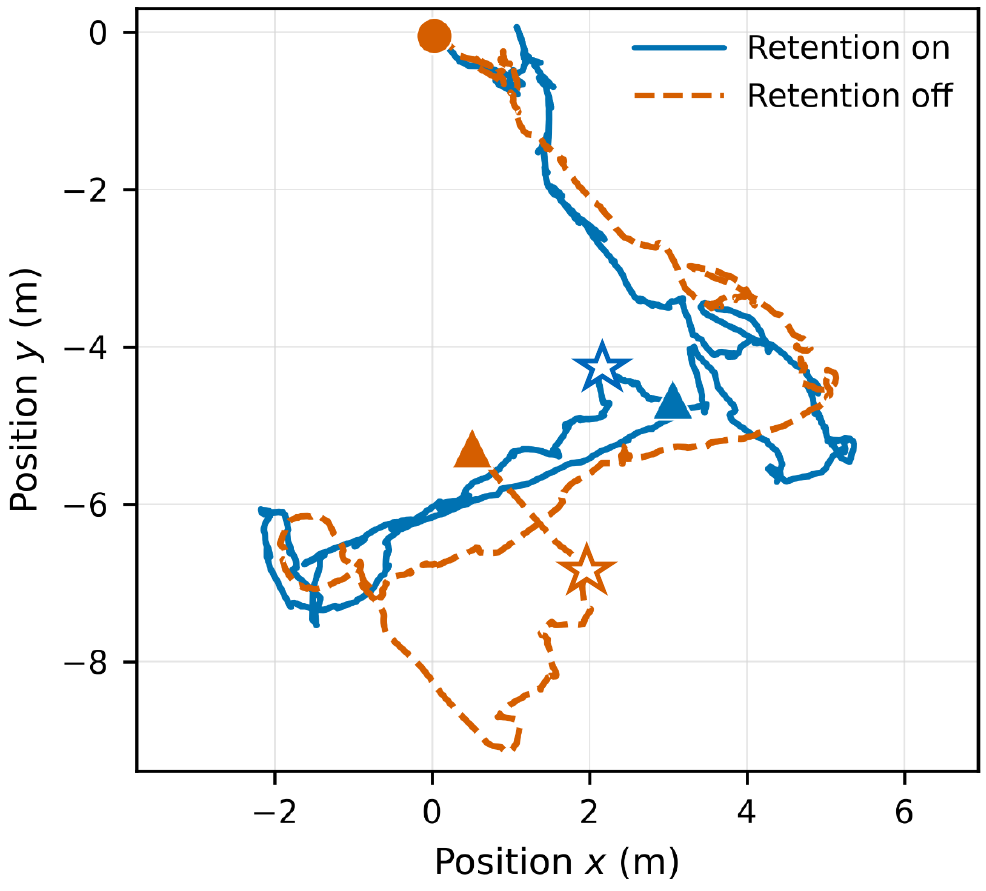}
        \caption{}
    \end{subfigure}
    \vspace{-0.1in}\caption{Qualitative ablation of finite-landmark retention on the Otoch Ha sequence from $1230$ to $1343$~s.
    (a) 3D--2D associations to the latest keyframe without (left) and with (right) retention; the upper and lower rows show the latest keyframe and current frame, respectively.
    (b) Estimated trajectories, where circles and triangles mark the starting and ending poses, respectively, and the star indicates the scene location shown in (a).
    Retention preserves finite-landmark support and maintains constrained tracking, whereas without retention these landmarks are rapidly marginalized, followed by tracking failure and drift.}
    \label{fig:retention_ablation}
\end{figure}

We address this imbalance by retaining previously initialized finite landmarks across short observation gaps.
At marginalization step $m$, let $\mathcal{W}_m$ and $\mathcal{R}_m\subset\mathcal{W}_m$ denote the active and removal-frame sets,
and let $\mathcal{O}_\ell$ be the observations of landmark $\mathbf{p}_\ell$.
Its surviving usable support is
\begin{equation}
    \begin{aligned}
        \mathcal{U}_{\ell,m}=\{(f,c)\in\mathcal{O}_\ell:\;&
        f\in\mathcal{W}_m\!\setminus\!\mathcal{R}_m,\\[-1mm]
        &d_{f\ell c}>0,\ \chi_{f\ell c}^{2}\leq\chi_{\max}^{2}\},
    \end{aligned}
    \label{eq:finite_retention_support}
\end{equation}
where $d_{f\ell c}=\mathbf{r}_{fc}^{T}(\mathbf{p}_\ell-\mathbf{o}_{fc})$ is the signed distance along the bearing ray,
and $\chi_{f\ell c}^{2}$ is the reprojection Mahalanobis error for landmark $\mathbf{p}_\ell$ at frame $f$ in camera $c$.
A finite landmark is retained only while it has valid, 
recent support outside the removal set, i.e., $|\mathcal{U}_{\ell,m}|\geq1$.
Its identity and surviving measurements remain explicit for a bounded interval, 
allowing new observations to restore multiview support before the landmark expires.
This policy extends the recoverable lifetime of metric structure 
without promoting bearing-only tracks or synthesizing measurements.
As illustrated in Fig. \ref{fig:retention_ablation}, 
it alleviates finite-landmark starvation and improves tracking performance.

\begin{figure*}[!t]
    \centering
    \begin{subfigure}{0.24\linewidth}
        \includegraphics[width=1\linewidth]{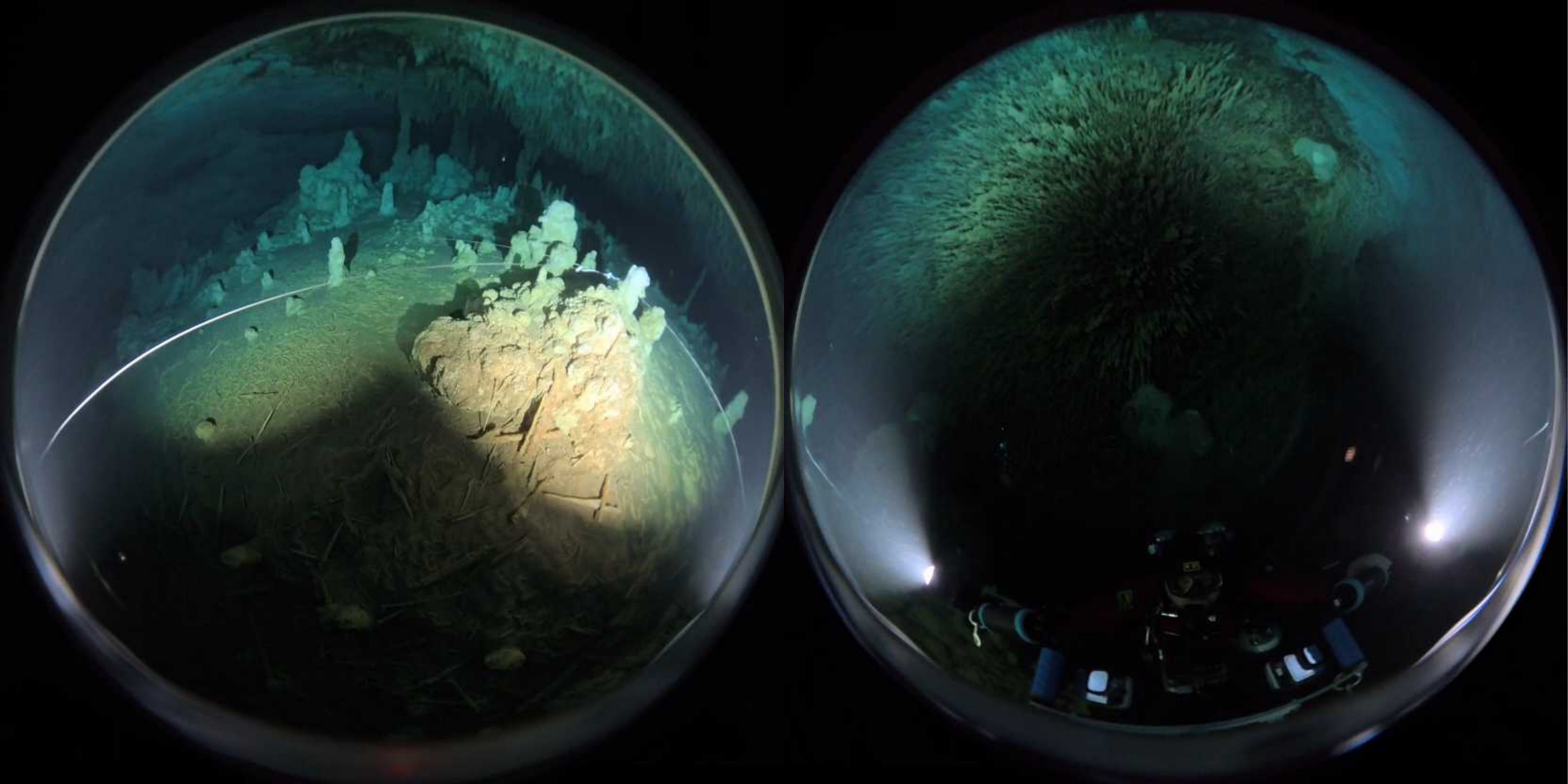}
        \caption{}
    \end{subfigure}
    \begin{subfigure}{0.24\linewidth}
        \includegraphics[width=1\linewidth]{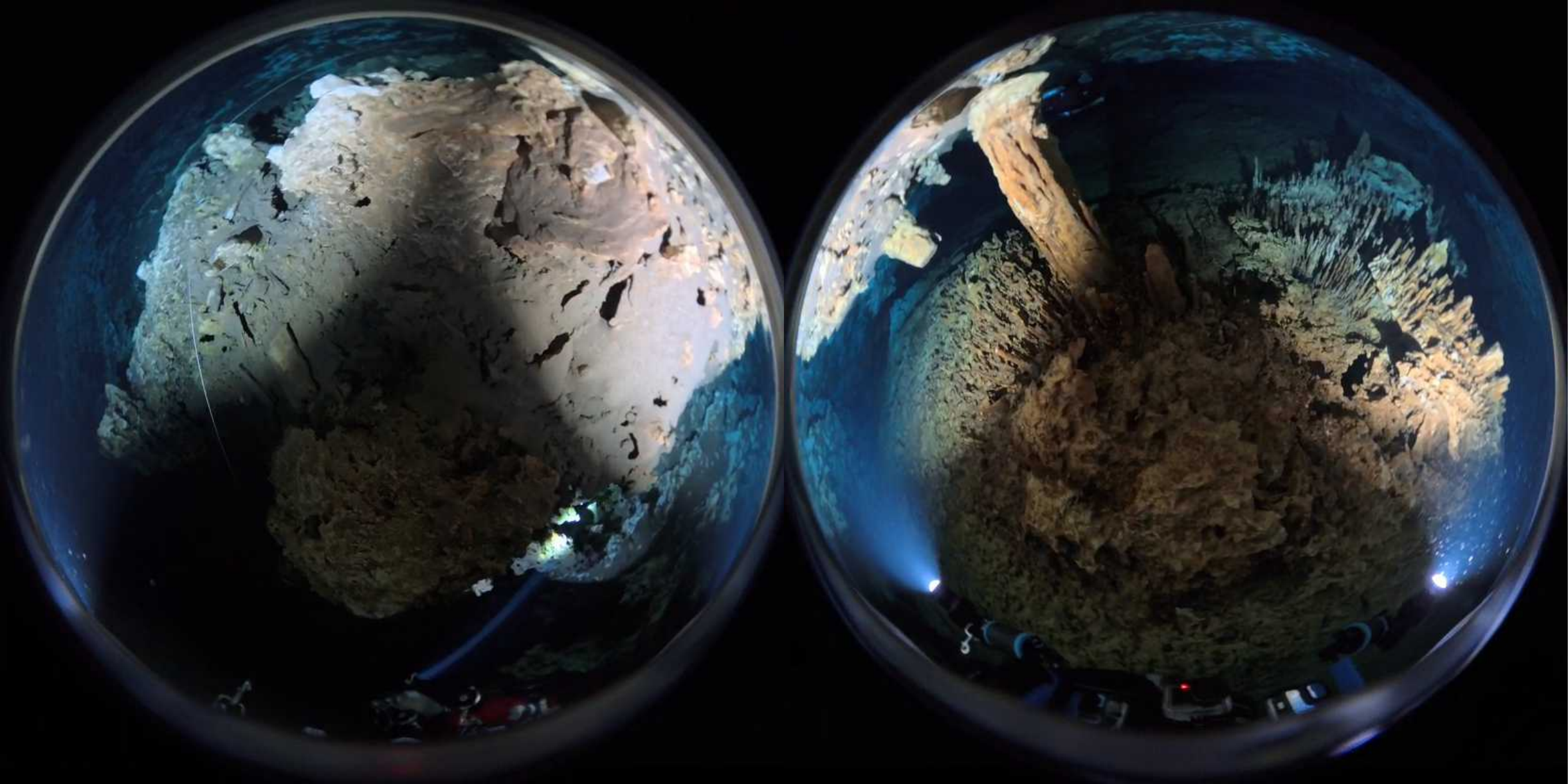}
        \caption{}
    \end{subfigure}
    \begin{subfigure}{0.24\linewidth}
        \includegraphics[width=1\linewidth]{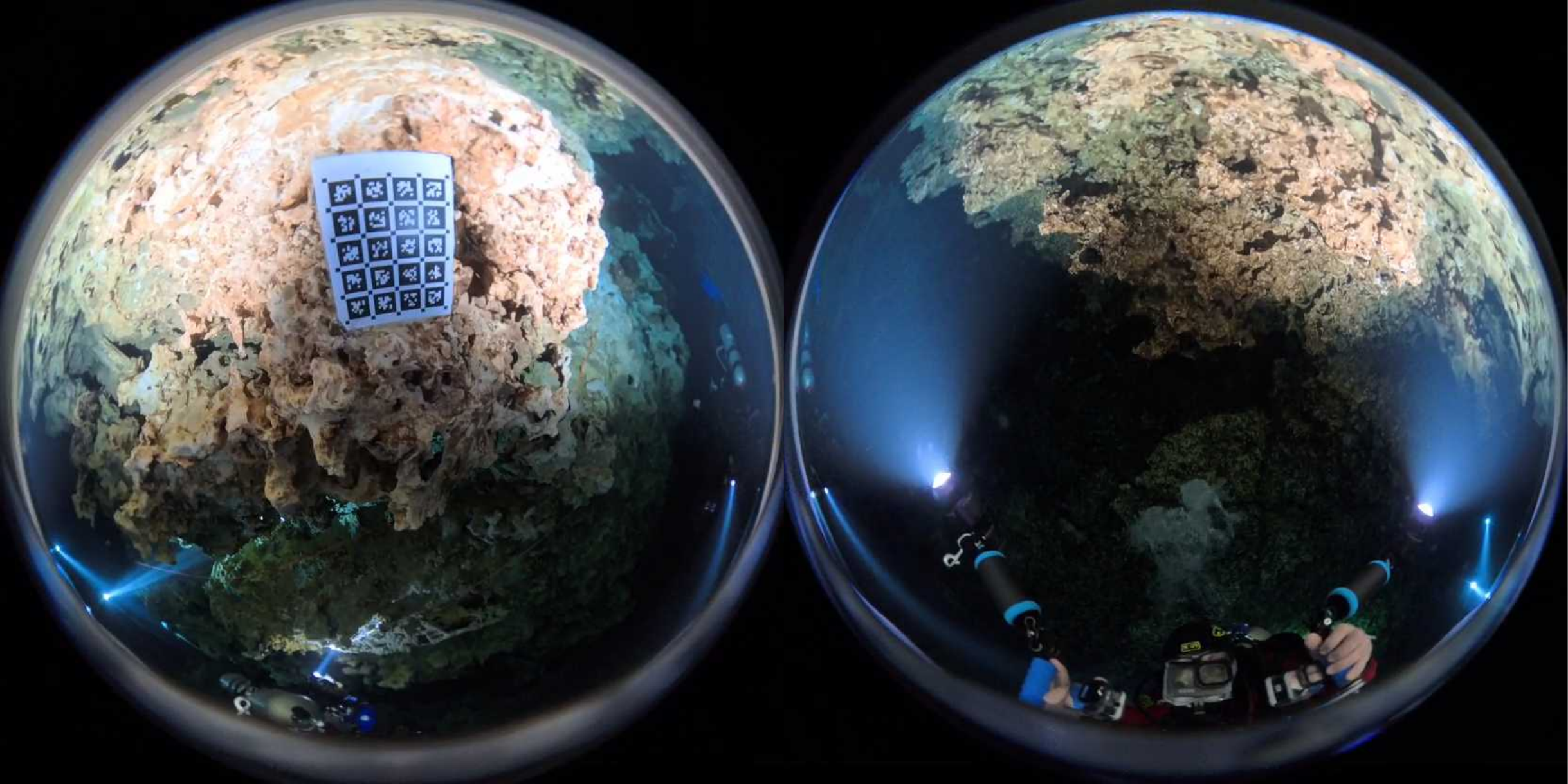}
        \caption{}
    \end{subfigure}
    \begin{subfigure}{0.24\linewidth}
        \includegraphics[width=1\linewidth]{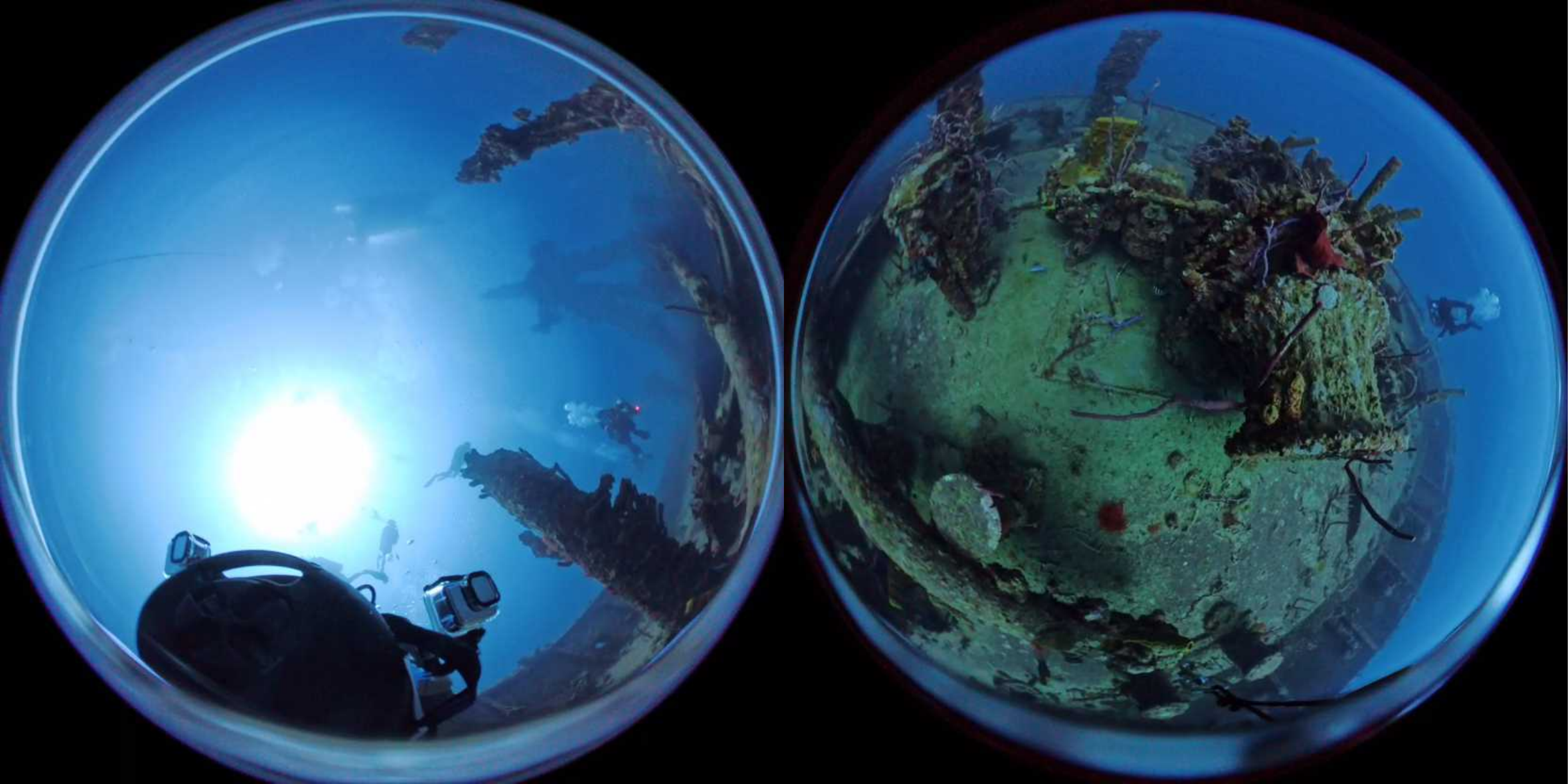}
        \caption{}
    \end{subfigure}
    \vspace{-0.1in}\caption{Representative front-lens (left) and rear-lens (right) views from the OmniAqua SLAM sequences:
    (a) Otoch Ha cave; (b) Tajma Ha cave; (c) Escondido cave; and (d) the SS Stavronikita shipwreck.}
    \label{fig:dataset_scenes}
\end{figure*}

\subsection{Omnidirectional Visual Inertial SLAM}
\label{subsec:omni_slam}
\subsubsection{Opposing-Fisheye Tracking and Keyframe Selection}
Our omnidirectional action camera forms a rigid dual-opposing-fisheye rig
whose lenses provide complementary rather than stereo-overlapping views.
Thus, one lens is still possible to provide sufficient visual support 
when the other suffers from weak visual condition, such as open water.

In our design, for each camera $c\in\{0,1\}$, association is restricted to same-camera temporal paths
only. Each lens thus maintains independent tracks and triangulates from rig motion;
Same-timestamp cross-camera matching is yet disabled, since we empirically observe that 
covisible tracks lie near strongly distorted image boundaries, and rarely
qualify to be promoted to metric landmarks.

The synchronized views instead fuse through a shared rig and IMU state,
and the local objective is
\begin{equation}
    \min_{\mathcal{X}}\ \sum_\ell\sum_{(f,c)\in\mathcal{O}_\ell^{\mathrm{fin}}}
    \rho\!\left(\|\mathbf{e}_{f\ell c}\|^2\right)
    +\mathcal{E}_{\mathrm{IMU}}+\mathcal{E}_{\mathrm{prior}},
    \label{eq:rig_state_fusion}
\end{equation}
where $\mathcal{X}$ denotes the local state variables, $\mathbf{e}_{f\ell c}$ is the reprojection residual vector,
and $\mathcal{O}_\ell^{\mathrm{fin}}$ contains the accepted finite observations.
Thus, disjoint camera-specific landmark sets constrain the same trajectory and inertial chain.

Keyframes are also selected for the complete rig.
Since the opposing views may differ sharply in quality, 
relying on a fixed primary camera as in~\cite{RahmanIROS2019a} discards complementary support, 
whereas reacting to either weak view would overpopulate the optimization window.
We instead ask whether at least one camera provides coherent support.
Specifically, $H_f^c\in\{0,1\}$ is the Boolean health predicate for camera $c$ at frame $f$; 
it is true only if association count, DS-adaptive bearing-space coverage and scatter,
and same-camera multiframe persistence all pass their thresholds.
The rig health is thus $H_f^{\mathrm{rig}}=\bigvee_c H_f^c$.
Finally, subject to minimum frame and time spacing, persistent poor support or maximum spacing
inserts the synchronized multicamera frame as one rig keyframe.

\subsubsection{Cross-camera Loop Closure Detection}

We retain one pose-graph vertex per synchronized rig keyframe but index its visual data by camera. 
Let $\mathbf{b}_k^c$ be the bag-of-words (BoW) vector of camera $c\in\{0,1\}$ at keyframe $k$. 
Each $\mathbf{b}_k^c$ queries both historical camera databases, 
producing the ordered pairs $c\!\rightarrow\!c'\in\{0\!\rightarrow\!0,0\!\rightarrow\!1,1\!\rightarrow\!0,1\!\rightarrow\!1\}$,
which exposes both same- and cross-camera revisits opportunities.

Candidate scores are normalized per current camera, since the opposing views may differ substantially in appearance and tracking quality. 
With $\mathcal{N}_k^c$ denoting covisible historical keyframes with more than 20 camera-$c$ landmarks,
we define
\begin{equation}
    s_{\mathrm{ref}}^c(k)=\min_{n\in\mathcal{N}_k^c}
    s\!\left(\mathbf{b}_k^c,\mathbf{b}_n^c\right),
    \qquad \tau_k^c=0.60\,s_{\mathrm{ref}}^c(k),
    \label{eq:camera_aware_bow_threshold}
\end{equation}
where $s(\cdot,\cdot)$ is the BoW similarity; 
candidate $(k,c)\!\rightarrow\!(h,c')$ requires $s(\mathbf{b}_k^c,\mathbf{b}_h^{c'})>\tau_k^c$. 
If $\mathcal{N}_k^c$ is empty, the nearest descriptor-bearing camera-$c$ view within the five preceding keyframes supplies $s_{\mathrm{ref}}^c(k)$; 
without either reference, verification is suppressed. 
This bounded same-camera fallback avoids an unconditional zero threshold.

We next reject cross-camera pairs with incompatible viewing directions. 
From the primary-camera pose and calibrated extrinsics,
\begin{equation}
    \begin{aligned}
        \mathbf{a}_{k}^{c}&=\mathbf{R}_{WC_0,k}\mathbf{R}_{SC_0}^{-1}
        \mathbf{R}_{SC_c}\begin{bmatrix}0&0&1\end{bmatrix}^{T}, \\
        \gamma_{kh}^{cc'}&=\cos^{-1}\!\left(\operatorname{clamp}
        \left((\mathbf{a}_{k}^{c})^{T}\mathbf{a}_{h}^{c'},-1,1\right)\right).
    \end{aligned}
    \label{eq:cross_camera_axis_gate}
\end{equation}
and a cross-camera candidate proceeds only when $\gamma_{kh}^{cc'}$ is below a configurable bound. 
Same-camera pairs bypass this gate, allowing valid cross-view closures after a rig rotation while saving geometrically implausible matching costs.

Geometric verification follows SVIn2~\cite{RahmanIROS2019a}, 
except that descriptors are extracted from keypoint tangent planes~\cite{eder2020tangent} 
to mitigate local content deformation and 
inliers are evaluated using camera-specific DS reprojection.

\section{EXPERIMENTAL RESULTS}

\subsection{Data Acquisition and OmniAqua SLAM Dataset}
We collected all sequences using a single Insta360 X5 in an underwater housing.
The camera measures $124.5\times46.0\times38.2\,\mathrm{mm}$ and weighs approximately $200\,\mathrm{g}$,
facilitating handheld operation underwater.
It records 5.7K omnidirectional video at $30\,\mathrm{FPS}$ and inertial measurements at $1000\,\mathrm{Hz}$.
Our Insta360 ROS~2 package extracts and synchronizes the visual--inertial streams and stores them in ROS~2 bag files.

\begin{figure}[!t]
    \centering
    \begin{subfigure}{0.45\linewidth}
        \includegraphics[width=1\linewidth]{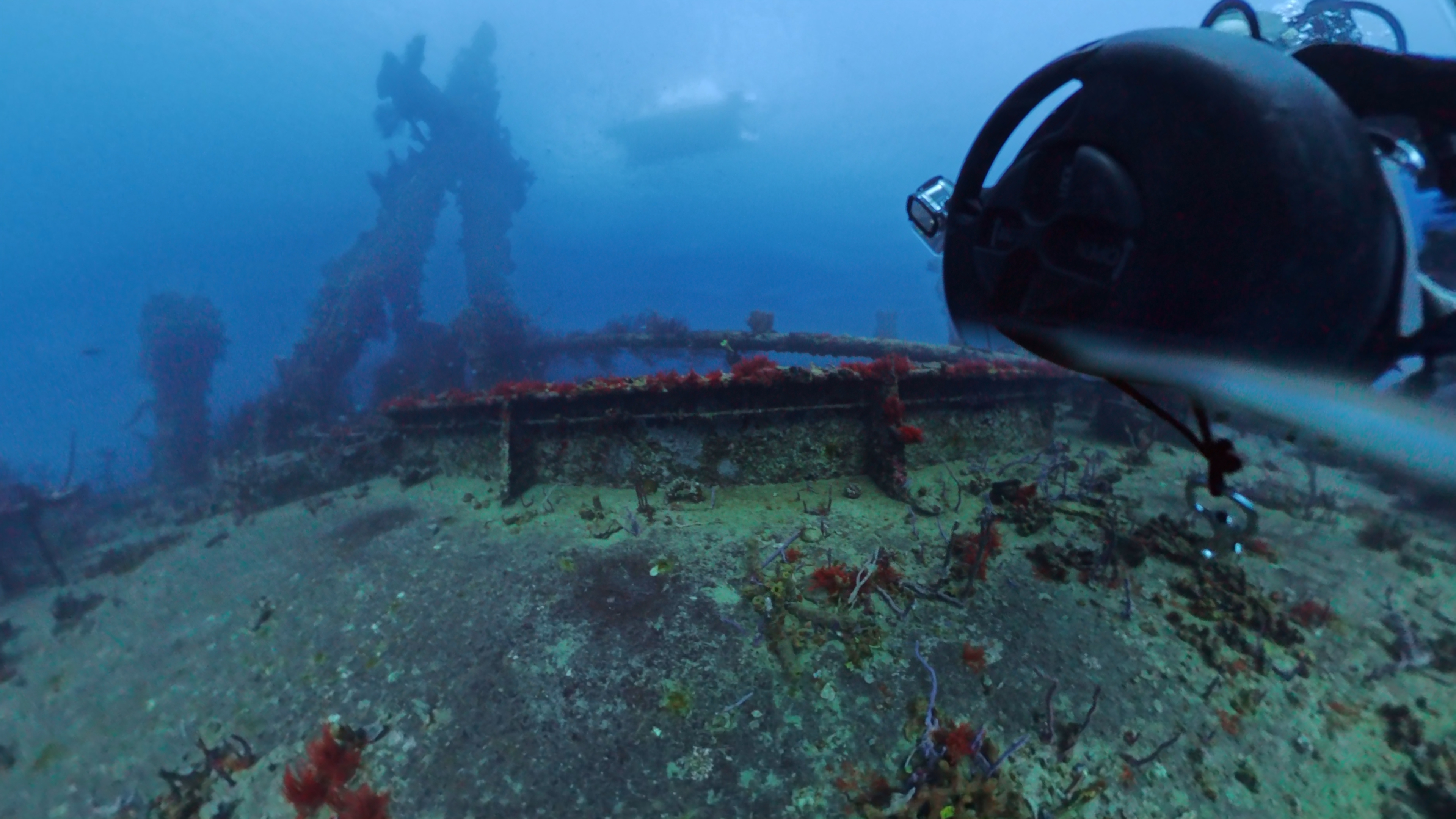}
        \caption{}
        \label{fig:undistorted_insta360_stav}
    \end{subfigure}
    \begin{subfigure}{0.45\linewidth}
        \includegraphics[width=\linewidth]{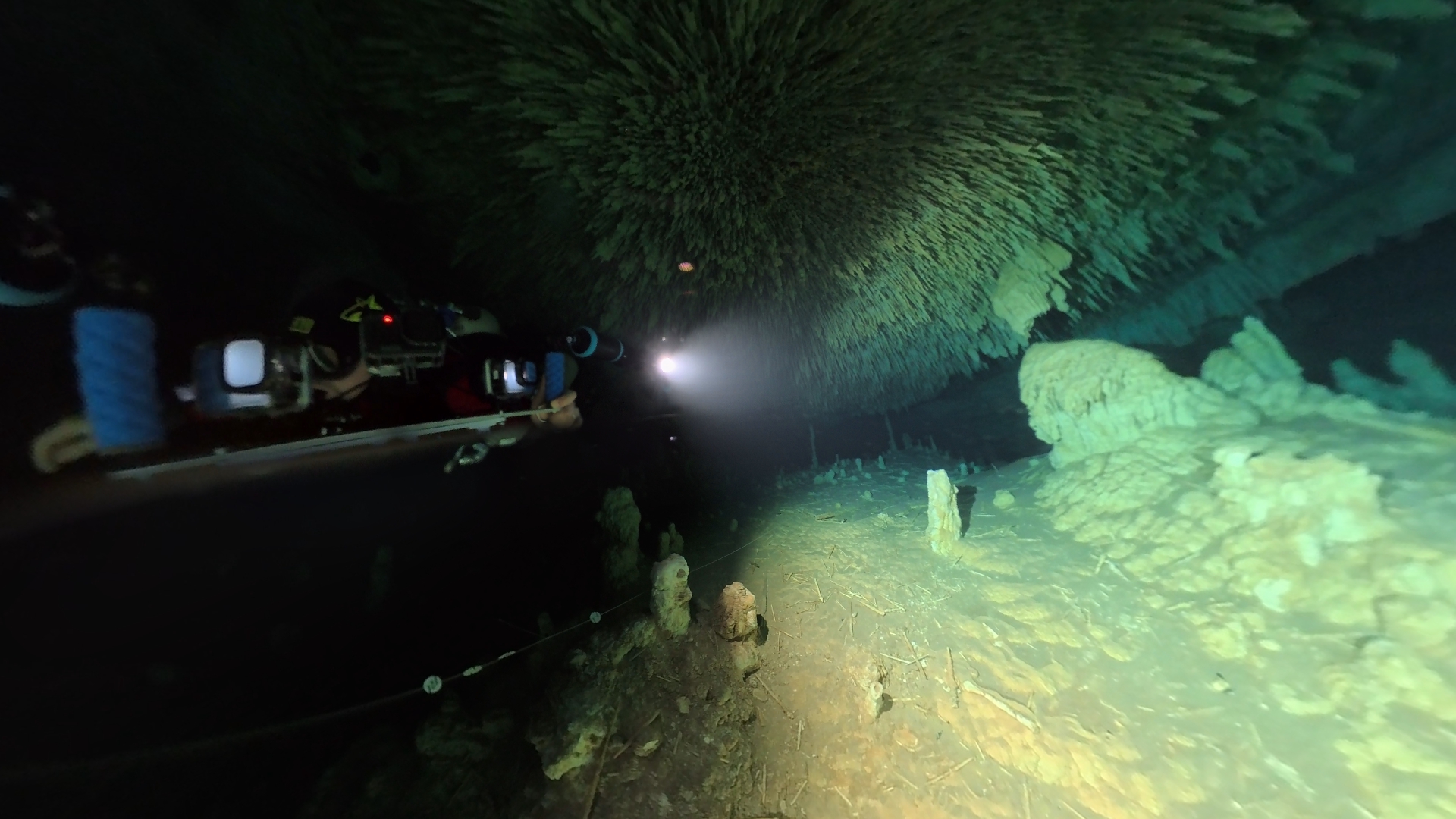}
        \caption{}
        \label{fig:undistorted_insta360_cave}
    \end{subfigure}
    \vspace{-0.1in}\caption{The example views from the Insta360 X5 undistorted in Insta360 Studio: 
    (a) Over the SS Stavronikita wreck with the DPV visible. (b) Inside the Otoch-Ha cave, Mexico.}
    \label{fig:undistorted_fisheye_views} 
\end{figure}

The OmniAqua SLAM dataset comprises four underwater sequences recorded in three Mexican caves 
and over the SS Stavronikita shipwreck off the coast of Barbados (Fig.~\ref{fig:dataset_scenes}).
The Insta360 X5 was handheld on a custom rig during the cave deployments and mounted on a diver propulsion vehicle (DPV) 
over the shipwreck; see Fig. \ref{fig:deployment_pic_stav}, enabling rapid coverage of the wreck.
The Escondido sequence covers over $600\,\mathrm{m}$ along a simple out-and-back route without loops.
Its recording lasted 45~min. 
The Tajma Ha and Otoch Ha sequences each exceed $1.8\,\mathrm{km}$ and 2~h; 
the former contains several loops, whereas the latter traverses multiple side tunnels.
The SS Stavronikita sequence covers over $1.2\,\mathrm{km}$ in 33~min.
Overall, the evaluated sequences span 33~min to 2~h 12~min and feature varying illumination, 
insufficient texture and dynamic scene elements (Table~\ref{tab:dataset_summary}).
The cave routes retrace their outbound paths and return to their starting locations, 
except Tajma Ha, which terminates nearby; the shipwreck route starts at the forward mast,
loops around the deck and superstructure, and ultimately returns to the same mast. 
Figure \ref{fig:undistorted_fisheye_views} shows example views from the Insta360 X5 from the deployments in Barbados and Mexico.

\begin{table}[!t]
\caption{Characteristics of the OmniAqua SLAM sequences.}
\vspace{-0.1in}\begin{center}
\begin{tabular}{c|cccc}
\hline
Sequence & Otoch Ha & Tajma Ha & Escondido & SS Stav. \\
\hline
\hline
Scene & Cave & Cave & Cave & Shipwreck \\
Illumination & Varying & Varying & Varying & Constant \\
Duration & 2~h 12~min & 2~h 04~min & 45~min & 33~min \\
Length (appr.) &1.8 km & 1.8 km & 600 m & 1.2 km\\
\hline
\end{tabular}
\label{tab:dataset_summary}
\end{center}
\end{table}

\begin{figure*}[!t]
    \centering
    \begin{subfigure}{\linewidth}
        \includegraphics[width=0.95\linewidth]{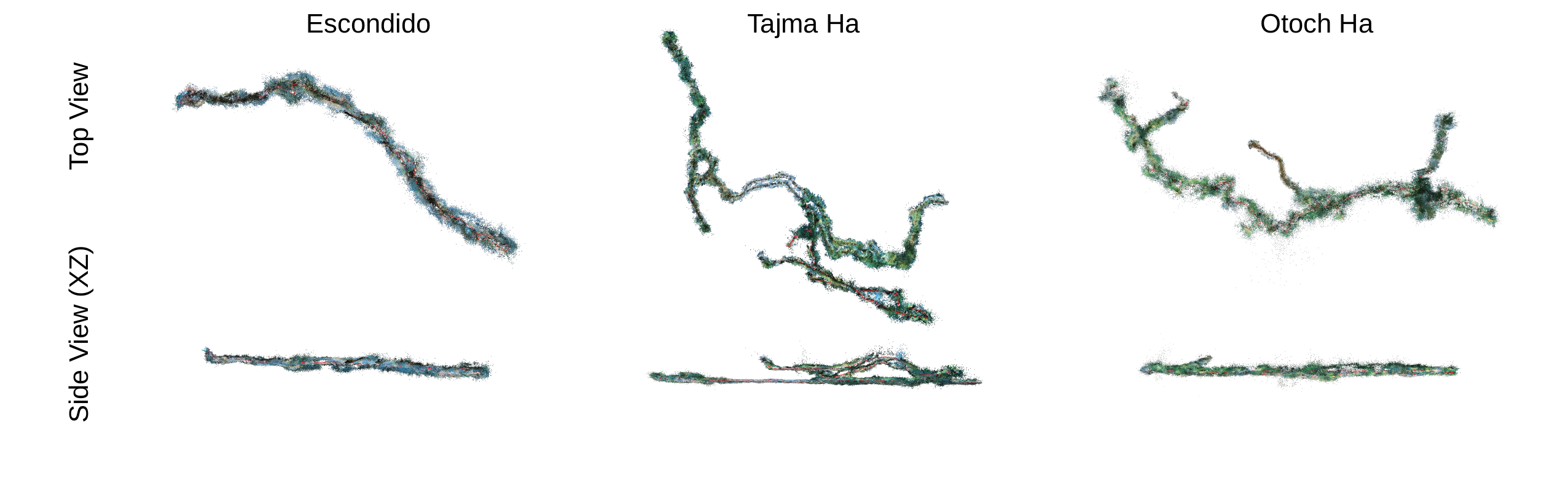}
        \vspace{-0.1in}\caption{Escondido, Tajma Ha, and Otoch Ha caves with top view and side view (XZ plane).}
        \label{fig:eval_res_caves}
    \end{subfigure}
    \begin{subfigure}{\linewidth}
        \includegraphics[width=0.95\linewidth]{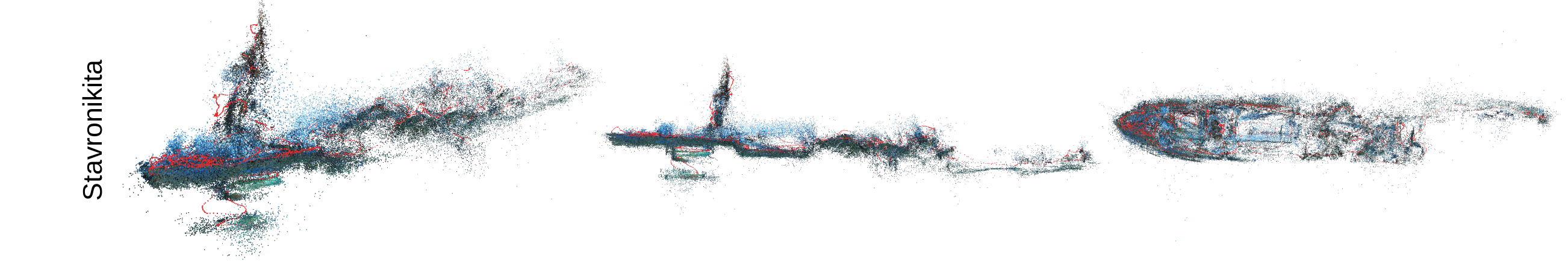}
        \vspace{-0.1in}\caption{SS Stavronikita shipwreck with 45-degree view, side view and top view from left to right.}
        \label{fig:eval_res_ship}
    \end{subfigure}
    \caption{OmniSVIn reconstructed landmarks and trajectory (red) for the four OmniAqua SLAM sequences.}
    \label{fig:eval_res_pcd_traj} 
\end{figure*}

Obtaining ground-truth trajectories in these unstructured, GPS-denied environments is impractical.
We therefore assess reconstruction quality qualitatively from the spatial consistency 
of reconstructed landmarks and approximate site dimensions measured by experienced divers.
Among the three Mexican cave sites, an existing map is available only for Otoch Ha.

\begin{figure}[!t]
    \centering
    \begin{subfigure}{0.3\linewidth}
        \includegraphics[width=1\linewidth]{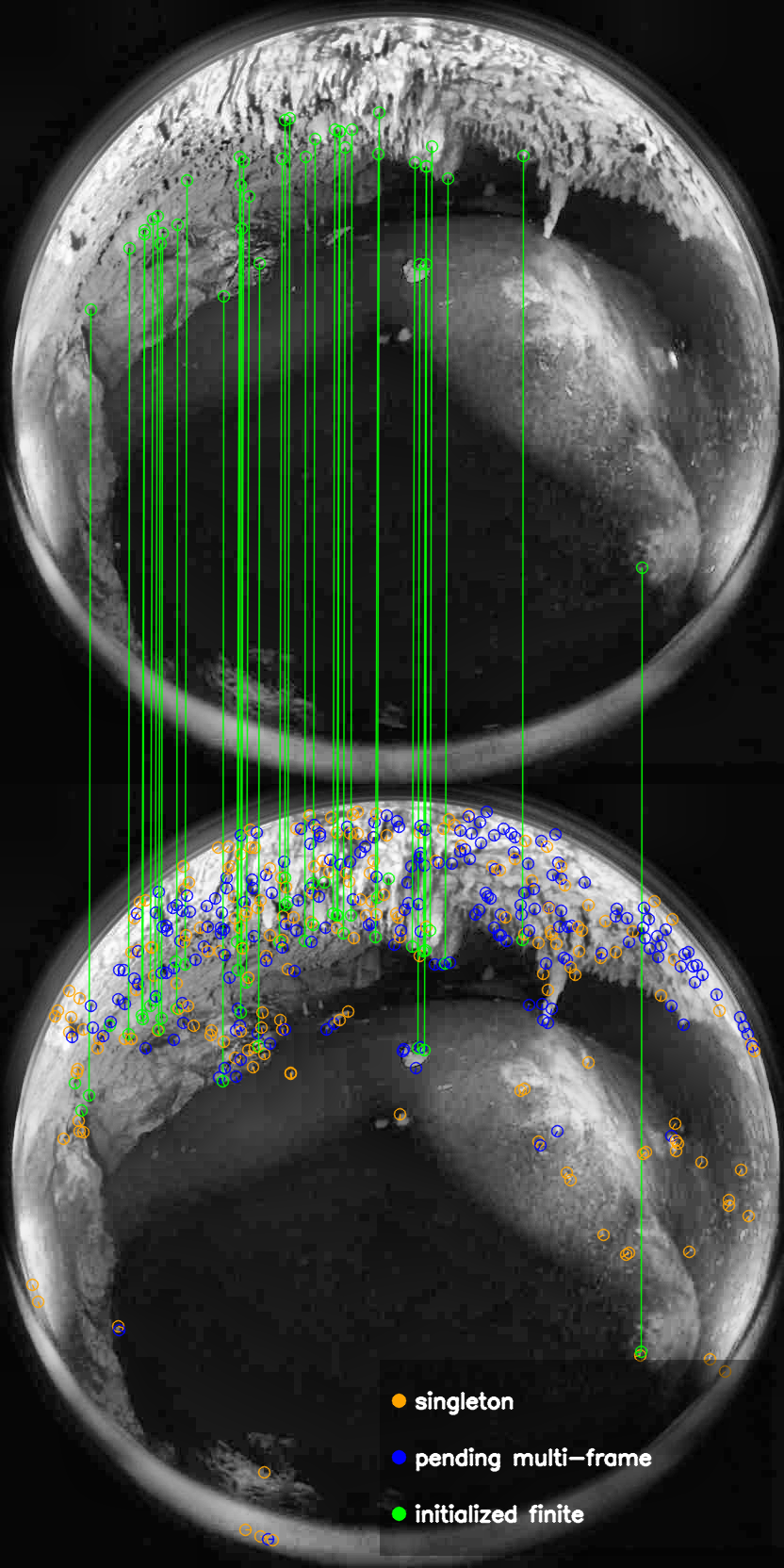}
        \caption{}
        \label{fig:edge_matching_case}
    \end{subfigure}
    \begin{subfigure}{0.6\linewidth}
        \includegraphics[width=\linewidth]{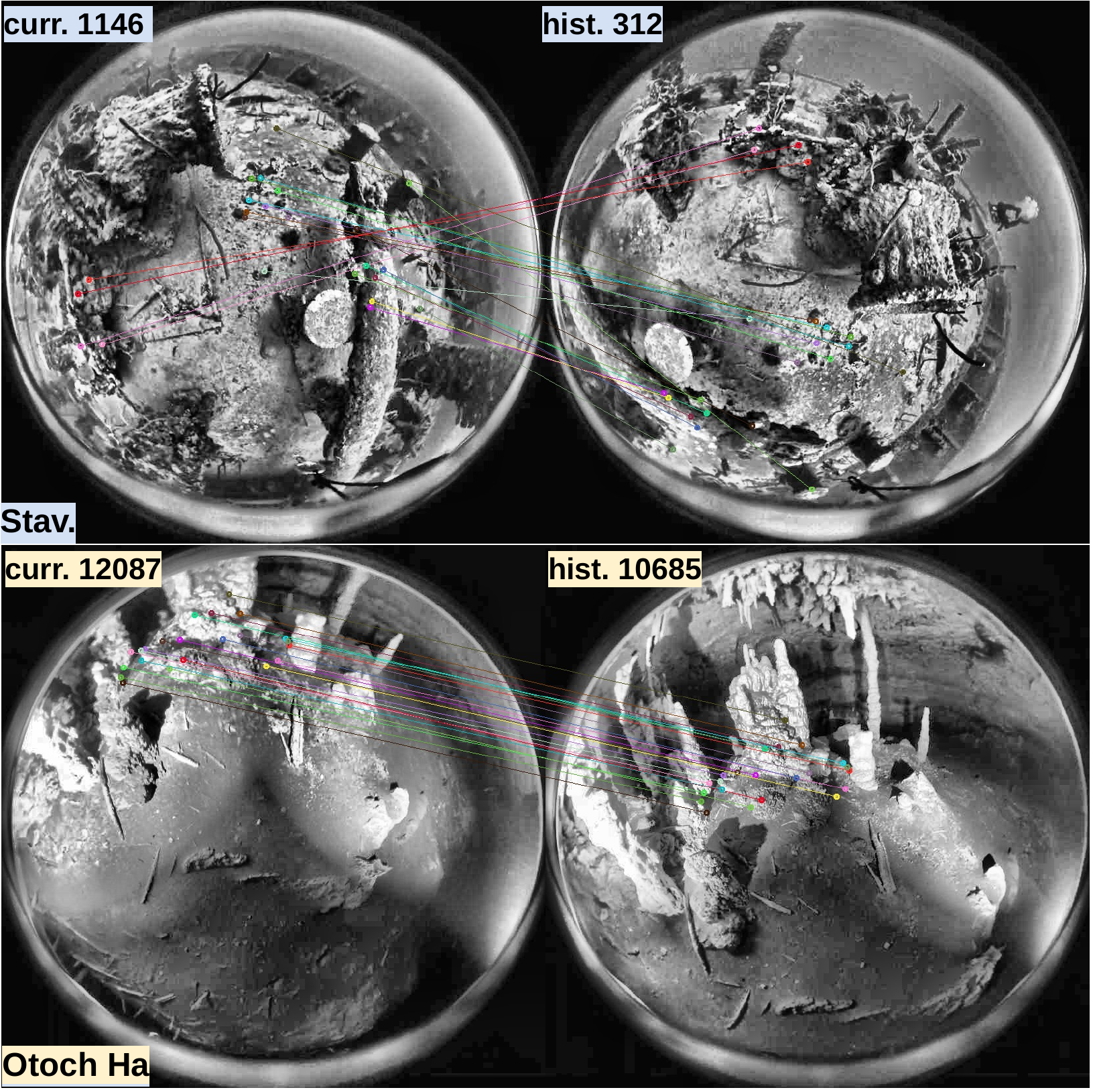}
        \caption{}
        \label{fig:loop_closure_case}
    \end{subfigure}
    \vspace{-0.1in}\caption{Feature associations enabled by the fisheye FoV.
    (a) Temporal tracks concentrated near the image boundary during a dark cave segment.
    (b) Accepted loop closure examples under substantial viewpoint change, 
        landmark-associated correspondences between the current (left) and historical (right) frames
        after outlier rejection.}
    \label{large_fov_cases} 
\end{figure}

\begin{figure}[!t]
    \centering
    \includegraphics[width=0.95\linewidth]{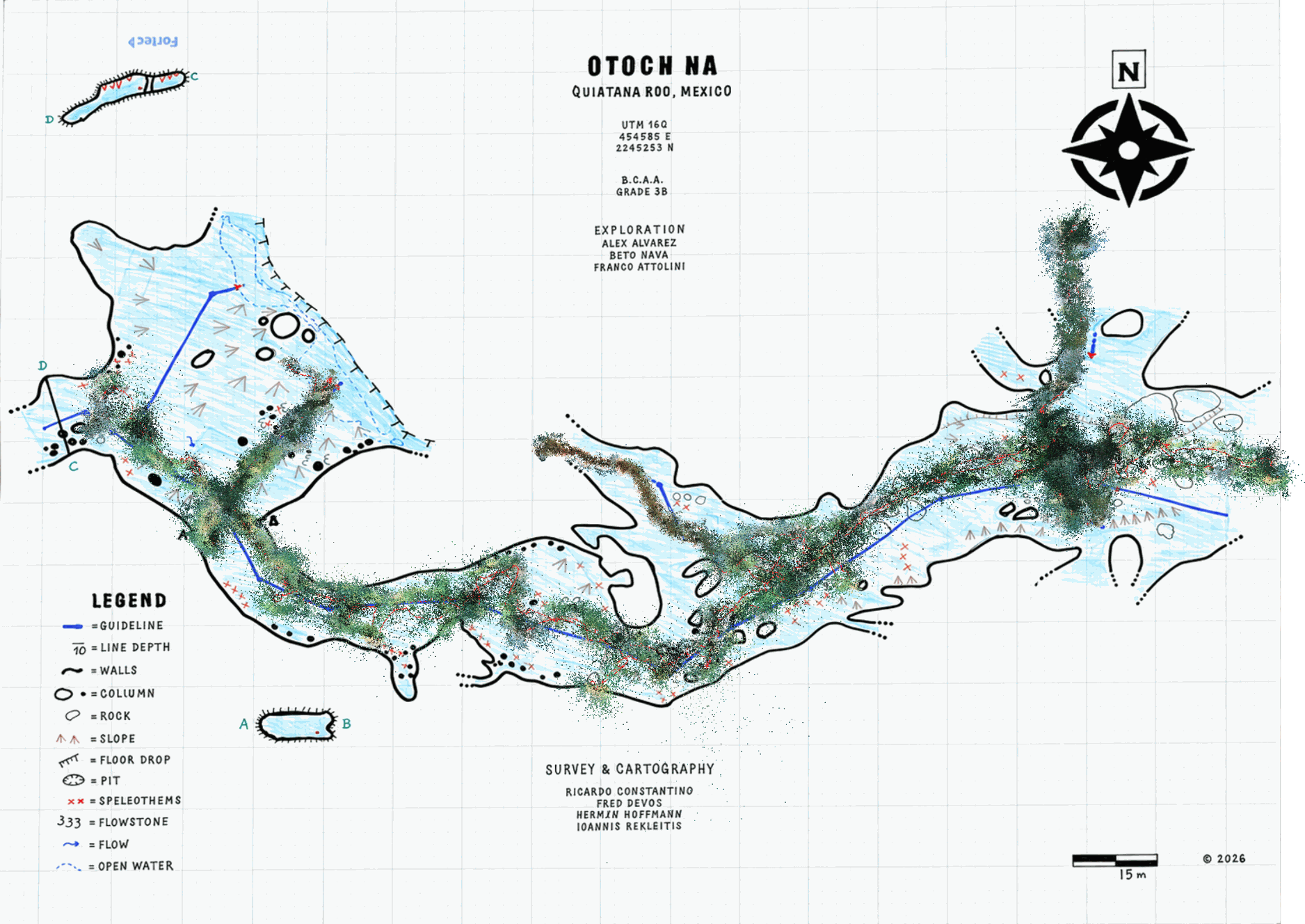}
    \vspace{-0.1in}\caption{Plan-view alignment of the estimated Otoch Ha trajectory (red) and reconstructed landmarks 
    with the manually surveyed cave map.}
    \label{fig:otocha_gt_align} 
\end{figure}

\subsection{Visual--Inertial Calibration of the Insta360 X5}
We estimate the IMU noise densities and random-walk parameters from an 11-h stationary recording using Allan variance~\cite{AllanVarianceRos}.
Camera intrinsics and camera--IMU extrinsics are then calibrated with Kalibr~\cite{furgale2013unified} while the camera remains in its underwater housing.
We evaluated the UCM, EUCM, KB and DS camera models for the lenses' $>200^\circ$ FoV.
Nevertheless, others are either divergent or less accurate due to the extreme distortion of this lens, and only
the DS model produced the lowest reprojection error, with a standard deviation of approximately $0.8$ pixels at $832\times832$ resolution.
For camera extrinsics calibration, we calibrate each lens--IMU pair independently 
since the lenses share too little FoV for an AprilGrid~\cite{olson2011apriltag} to be observed reliably in both views.

\begin{figure}[!t]
    \centering
    \begin{subfigure}{1\linewidth}
        \includegraphics[width=1\linewidth]{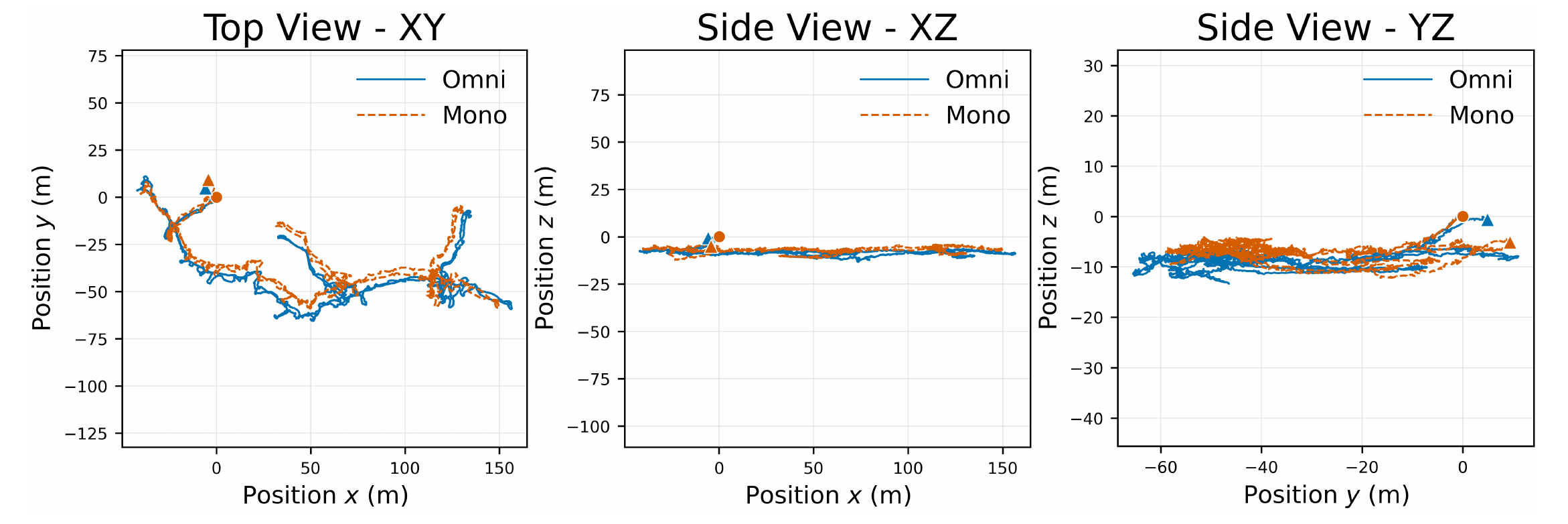}
        \caption{Otoch Ha cave}
    \end{subfigure}
    \begin{subfigure}{1\linewidth}
        \includegraphics[width=1\linewidth]{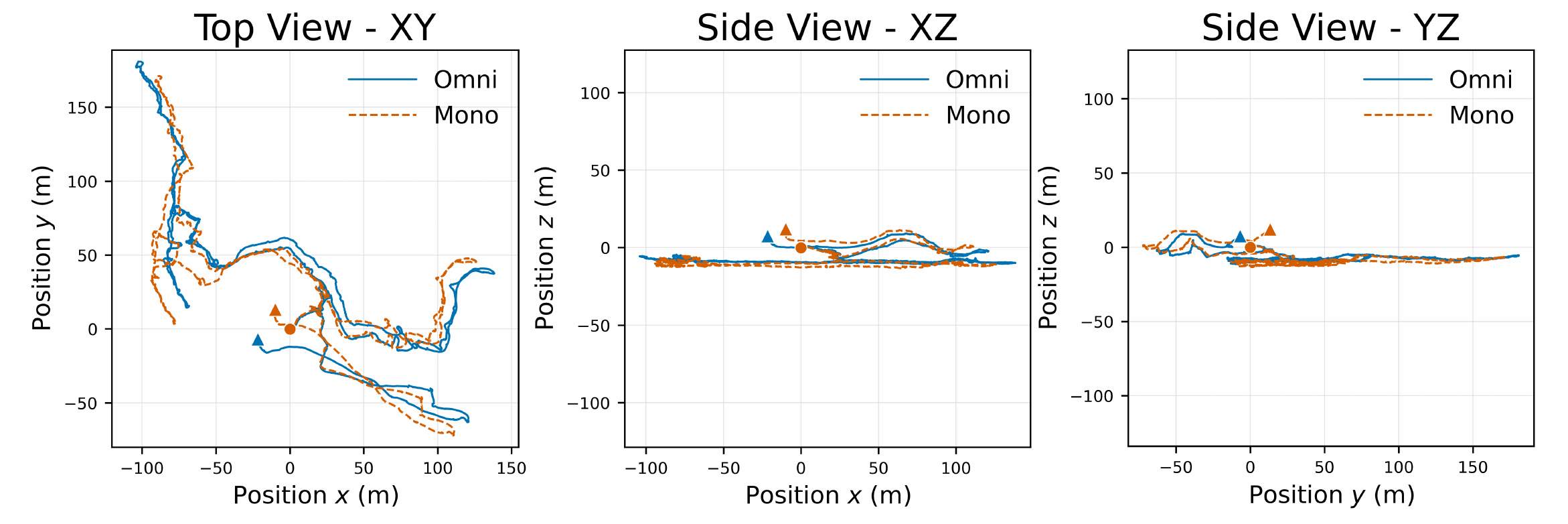}
        \caption{Tajma Ha cave}
    \end{subfigure}
    \begin{subfigure}{1\linewidth}
        \includegraphics[width=1\linewidth]{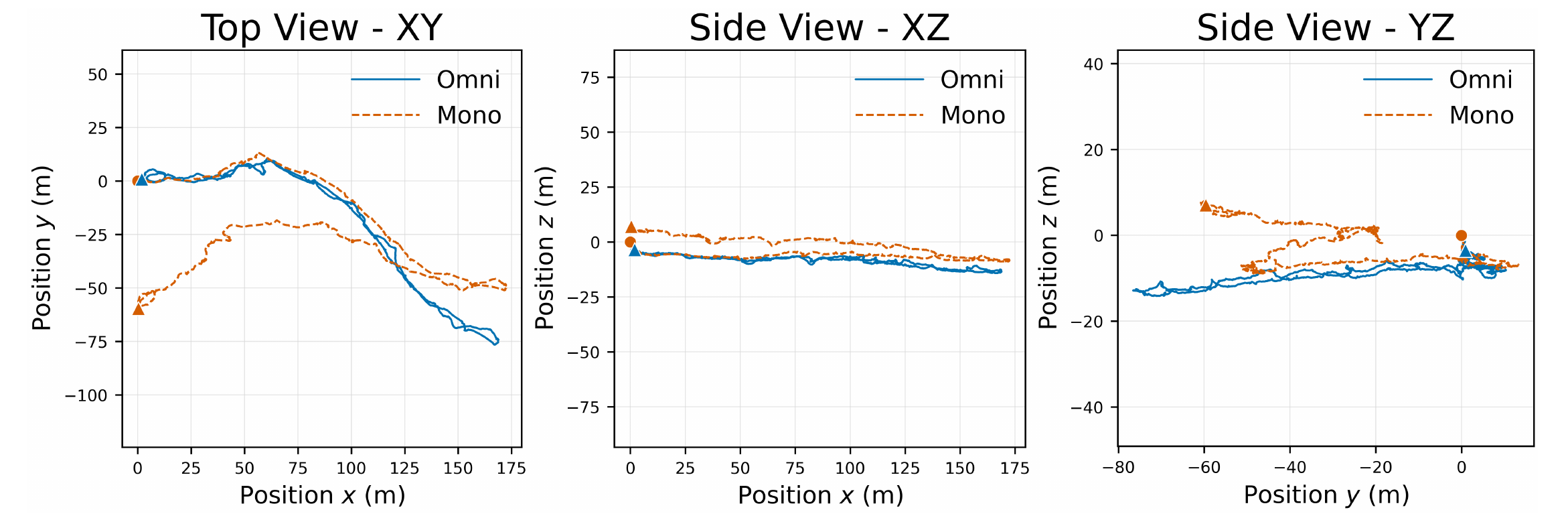}
        \caption{Escondido cave}
    \end{subfigure}
    \begin{subfigure}{1\linewidth}
        \includegraphics[width=1\linewidth]{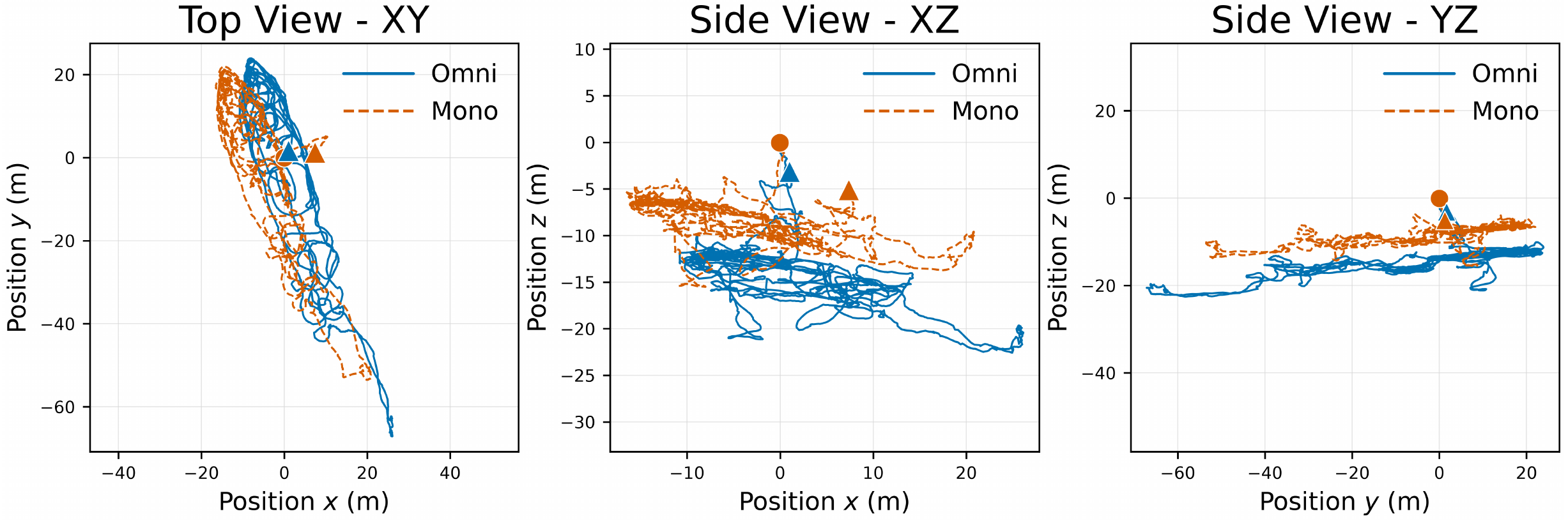}
        \caption{SS Stavronikita shipwreck}
    \end{subfigure}
    \caption{Metric-scale trajectory estimates from OmniSVIn (blue, solid) and 
    the monocular fisheye baseline (orange, dashed) on the OmniAqua SLAM sequences.
    Circles and triangles denote the aligned starting poses and the corresponding ending poses, respectively.}
    \label{fig:eval_res_omni_mono}
\end{figure}

\subsection{Qualitative Evaluation on the OmniAqua SLAM Dataset}

We evaluate OmniSVIn on the OmniAqua SLAM dataset and compare it with its monocular fisheye mode as a baseline.
Raw 5.7K video is downsampled to $832\times832$ pixels at $30\,\mathrm{FPS}$, 
while IMU data retain their $1000\,\mathrm{Hz}$ sampling rate.
Static masks exclude image regions occupied by the diver or DPV, 
and sequences are replayed at $0.5\times$ speed to prevent frame loss.
For each sequence, the monocular baseline uses the view with greater feature visibility.
We therefore select the floor-facing front lens for the cave sequences 
and the wreck-facing rear lens for the shipwreck sequence (Fig.~\ref{fig:dataset_scenes}).

Both configurations share all parameters except those specific to omnidirectional processing.
Contrast-limited adaptive histogram equalization (CLAHE)~\cite{zuiderveld1994contrast,RahmanIROS2019a} 
uses a clip limit of 5.0 and an $8\times8$ grid at image pre-processing step to improve feature detection.
Both configurations enable finite-landmark retention, use a 28-pixel BRISK uniformity radius,
and detect at most 500 keypoints per frame.
The keyframe and IMU window sizes are 8 and 3, respectively.
Loop closure requires a minimum keyframe separation of 40 and at least 16 inliers.
For OmniSVIn, the maximum keyframe interval is the smaller of 15 frames and $0.75\,\mathrm{s}$.
Cross-camera loop verification runs in parallel and rejects view pairs 
whose optical-axis angle exceeds $120^\circ$.

Across these long sequences and complex underwater environments, 
both OmniSVIn and the monocular baseline maintained uninterrupted tracking, 
demonstrating robust long-duration operation.
During dark cave segments, OmniSVIn maintained visual constraints from the few reliable features near the fisheye boundary (Fig.~\ref{fig:edge_matching_case}).
These observations demonstrate the value of using the double sphere (DS) camera model 
to preserve the full fisheye FoV under spatially uneven visibility.

The reconstructed landmarks remained spatially coherent across repeated traversals (Fig.~\ref{fig:eval_res_pcd_traj}).
Manual inspection confirmed that all accepted loop closures were correct; no false loop closure was detected.
For Otoch Ha, the trajectory and landmarks also agreed with the overall geometry of the manually surveyed cave map (Fig.~\ref{fig:otocha_gt_align}).

We also evaluated the endpoint drift by OmniSVIn against the monocular baseline 
on Otoch Ha, Escondido, and Stavronikita quantitatively besides qualitative comparison (Fig.~\ref{fig:eval_res_omni_mono}), 
which is $7.708/11.942\,\mathrm{m}$, $4.071/60.018\,\mathrm{m}$, and $3.032/9.050\,\mathrm{m}$, respectively.
Cavelines are followed in Otoch Ha and Escondido, and due to the fact that the start and endpoints do not coincide in Tajma Ha, its endpoint drift is not evaluated.
The smaller values for OmniSVIn indicate that complementary views benefit more consistent trajectory estimation under changes in illumination and texture.

Fig.~\ref{fig:loop_closure_case} demonstrates that loop closures are still achievable under large baseline and viewpoint change thanks to the intact ultra-wide FoV,
which would otherwise be omitted by perspective images. 
It is also worth noting that the local distortion does not compromise the matching between keypoints with large pixel translation 
due to the tangent-plane descriptor extraction.
No cross-camera loop closures occurred in the experiments, 
since the lenses maintained fixed upward- and downward-facing orientations for the entire duration; 
side-facing lenses would create such opportunities during reciprocal traversals.

\section{CONCLUSIONS}
This paper presented OmniSVIn, an omnidirectional underwater VI-SLAM system
that processes raw dual-opposing-fisheye imagery using native DS projection, preserving the full $360^\circ$ FoV.
Deferred landmark promotion and finite-landmark retention improve landmark reliability and persistence under uncertain underwater observations.
Opposing-fisheye tracking and keyframe selection sustain estimation across complementary views, while cross-camera loop closure improves global consistency.
We also introduced the OmniAqua SLAM dataset, 
comprising four long-duration cave and shipwreck sequences.
Across these sequences, OmniSVIn maintained uninterrupted tracking 
and produced spatially coherent landmark maps 
and globally consistent trajectory estimates 
under changing illumination, insufficient texture, and dynamic scene content.
These findings indicate that compact omnidirectional action cameras 
provide a practical sensing platform for long-duration underwater mapping.
Future work will extend OmniSVIn toward dense, photorealistic omnidirectional mapping
to provide richer scene representations for underwater inspection and documentation.


\section*{ACKNOWLEDGMENT}
This research has been supported in part by the National Science Foundation under 
awards 2534503 and 2545370. The authors gratefully acknowledge the assistance of 
John Kendall and Herwig Karl Ludwig Albert Hoffmann during data collection.
We also thank the Woodville Karst Plain Project (WKPP), 
El Centro Investigador del Sistema Acuífero de Quintana Roo A.C. (CINDAQ), 
Global Underwater Explorers (GUE), Fred Devos and Ricardo Constantino, 
and Project Baseline for their invaluable support in providing access to challenging underwater cave environments. 
The authors further acknowledge the equipment support provided by 
Halcyon Dive Systems, Teledyne FLIR LLC, and KELDAN GmbH. 

\bibliographystyle{template/IEEEtran}
\bibliography{IEEEabrv,pubs,refs}


\end{document}